%% file: superdose.tex
\documentclass[10pt]{article}
\usepackage{arxiv}
\usepackage{graphicx}
\usepackage{booktabs}
\usepackage{placeins}
\usepackage{needspace}
\usepackage{amsmath}
\usepackage{caption}
\usepackage{wrapfig}
\usepackage{tikz}
\usetikzlibrary{arrows.meta,shapes.geometric,positioning}
\usepackage{enumitem}
\usepackage{tabularx}
\usepackage{makecell}
\definecolor{stepyellow}{HTML}{FFF2A8}
\definecolor{flowteal}{HTML}{1F6F8B}
\definecolor{mechblue}{HTML}{2A78D6}
\definecolor{wmorange}{HTML}{EB6834}
\definecolor{poaqua}{HTML}{1BAF7A}
\newcommand{\added}[1]{#1}
\newcommand{\changed}[1]{#1}
\newcommand{\moved}[1]{#1}

\title{SuperDose: Sample-Efficient Treatment Learning Inside a Neural World Model for Mechanistic Physiological Models}
\shorttitle{SuperDose: treatment learning inside a neural world model}
\author{Bing Hu$^{1,*}$ \qquad Helen Chen$^{1,2}$ \qquad Anita T. Layton$^{1,3,4,5}$\\[0.6em]
{\small $^{1}$Cheriton School of Computer Science, $^{2}$School of Public Health Sciences,}\\
{\small $^{3}$Department of Applied Mathematics, $^{4}$Department of Biology, $^{5}$School of Pharmacy,}\\
{\small University of Waterloo, Waterloo, Ontario, Canada}\\[0.4em]
{\small $^{*}$Corresponding author: b25hu@uwaterloo.ca}}
\date{}

\begin{document}
\maketitle

\begin{abstract}
Mechanistic models of physiology can serve as virtual patients for learning treatment policies, but model-free reinforcement learning may require tens of millions of simulated steps.
We examined whether fitting a neural world model to simulator transitions could reduce this computational cost, including when the simulator provides no usable gradient.
SuperDose fits a \emph{world model} to predict physiological state one control step ahead and trains a dosing policy by backpropagating the treatment objective through 32-step rollouts of the learned model.
We evaluated SuperDose using a published potassium homeostasis model and the UVA/Padova type 1 diabetes simulator with insulin-pump rules.
We compared it with model-free reinforcement learning, direct training through the mechanistic model, and tuned conventional dosing rules.
World-model training matched the treatment score achieved by direct training through the mechanistic model while requiring up to 8.9-fold fewer simulations. With insulin-pump rules, for which the exact gradient is zero almost everywhere, it matched training through a manually relaxed simulator. Learned policies maintained normal-range potassium as long as a tuned dosing rule and kept glucose in range 83.5\% of the time, compared with 77.5\% for a tuned proportional-integral-derivative controller. A world model fitted once to one million designed simulations also reproduced published experiments within 0.04 mmol/L and supported additional applications without further mechanistic simulation, although rollouts diverged for some held-out virtual adults with diabetes.
Neural world models can substantially reduce the mechanistic-model simulations required to learn treatment policies, including when the simulator provides no usable gradient. Their reliability, however, depends on adequate coverage of the relevant states and interventions in the training data. These findings apply to simulated physiological systems and do not establish clinical treatment performance.
\end{abstract}


\section{Introduction}
\begin{wrapfigure}[13]{r}{0.46\linewidth}
\vspace{-3.5em}
\centering
\includegraphics[width=0.9\linewidth]{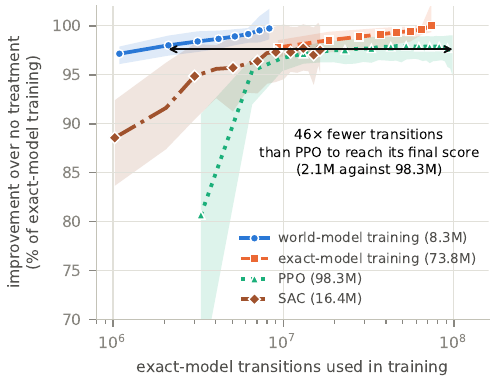}
\vspace{-0.5em}
\caption{\added{Training cost of four ways to learn potassium dosing to a 4.2~mmol/L target, on 512 held-out patients; 0\% is no treatment, and 100\% the final score of exact-model training.}}
\label{fig:curves}
\vspace{-2.4em}
\end{wrapfigure}
Mechanistic models of physiology encode detailed biological knowledge and are widely used to investigate system function, test mechanistic hypotheses, and predict responses to perturbations that are difficult to study experimentally \added{\cite{Hallow_2014, stadt2022potassium, xie2018simglucose}}.
Many such models, however, are computationally expensive: they may resolve spatial structure, solve nonlinear systems at every time step, or rely on legacy numerical solvers. Computational cost becomes prohibitive when a model must be run repeatedly, e.g., to simulate large virtual cohorts, estimate patient parameters, or learn treatment policies.

Neural surrogates provide one way to reduce this computational cost. Existing surrogates of mechanistic physiological models have largely mapped model parameters to steady-state outputs~\citep{layton2026surrogate}, enabling much faster repeated evaluation. Related approaches, including physics-informed neural networks and neural ordinary differential equations, incorporate governing equations or dynamical structure into learning~\citep{Raissi_2019,chen2018neuralode}. Treatment optimization, however, requires predicting how physiological states evolve in response to treatment and external inputs. One approach is therefore to learn a dynamic surrogate; another is to learn the treatment policy directly within the mechanistic simulator.

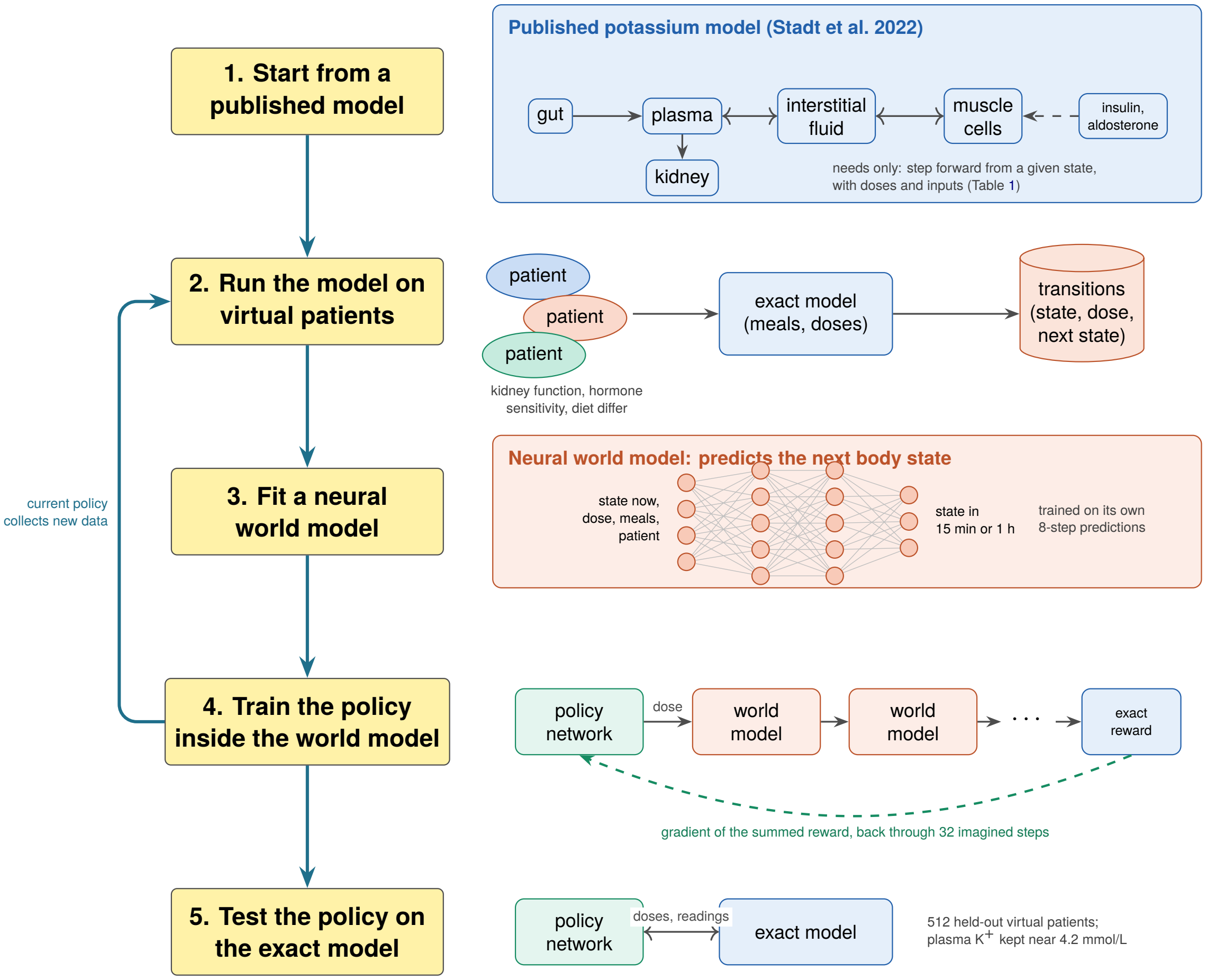
\begin{figure}[t]
\centering
\resizebox{0.92\linewidth}{!}{\input{fig_method.tex}}
\caption{Method overview.
\changed{(1)~The starting point is a published mechanistic model, here the potassium model of \citet{stadt2022potassium}; the type 1 diabetes simulator is used in the same way.}
(2)~The model is run on virtual patients who differ in kidney function, hormone sensitivity and diet.
\changed{(3)~A neural network, i.e., the world model, learns to predict the body state one control step ahead.
(4)~The treatment policy is trained inside the world model: the gradient of the treatment score flows back through 32 imagined steps, and the improved policy collects new data in the exact model (feedback arrow).}
(5)~The final policy is tested on the exact model with held-out virtual patients.}
\label{fig:method}
\end{figure}
Reinforcement learning provides the latter approach. 
Model-free methods such as proximal policy optimization (PPO)~\citep{schulman2017ppo} require neither model derivatives nor an explicit representation of the dynamics, but may require tens of millions of simulated transitions. Off-policy methods such as soft actor-critic (SAC)~\citep{haarnoja2018sac} can reduce this burden by reusing simulated transitions. If the simulator is differentiable, treatment policies can instead be optimized by backpropagating directly through simulated trajectories~\citep{xu2022shac}, extracting more information from each simulation. This approach, however, requires differentiable model equations and is unsuitable for models containing switches, thresholds, or numerical solvers that do not provide useful derivatives.

Model-based reinforcement learning offers another approach. A neural world model learns the simulator's state transitions, after which a controller can be trained through trajectories generated by the learned model \citep{ha2018worldmodels,janner2019mbpo,hafner2020dreamer}. Short imagined rollouts limit the accumulation of model error, while a value function estimates outcomes beyond the rollout \citep{janner2019mbpo,hafner2020dreamer}.
SuperMimic~\citep{liao2026supermimic} recently combined this framework with differentiable policy optimization: a world model is fitted to simulator transitions, the controller is trained by backpropagating through short rollouts of the world model, and the model is repeatedly updated with data collected by the improving controller. Because the world model is differentiable by construction, the underlying simulator need not be.

In this study, we introduce SuperDose (Fig.~\ref{fig:method}), which applies this approach to mechanistic physiological models. We first consider the whole-body potassium homeostasis model of Stadt et al.~\cite{stadt2022potassium}, where treatment consists of dosing potassium supplementation and altering renal potassium secretion to maintain plasma potassium near 4.2 mmol/L. Because this model's equations are smooth, policies trained through the world model can be compared directly with policies trained by differentiating through the mechanistic model itself. 
We then test SuperDose on a diabetes simulator~\cite{Kovatchev_2009} with insulin-pump rules, whose model equations involve discrete switches and are thus unsmooth; thus, its exact gradient can be uninformative.

Two broader questions remain. 
Can a learned world model substantially reduce the mechanistic-model simulations required to learn effective treatment policies, including when the mechanistic model provides no usable gradient? 
Can a world model trained for broader coverage serve as a reusable dynamic surrogate for other computationally intensive tasks? 
To answer these questions, we evaluate SuperDose not only for treatment learning but also for reproducing physiological trajectories and published experiments, estimating patient-specific parameters, and training policies for new treatment objectives without additional mechanistic-model simulations.

\begin{table}[t]
\centering\scriptsize
\caption{The three kinds of training compared in this paper.
\changed{All three train the same policy network, which maps recent measurements (plasma potassium, or glucose from a continuous glucose monitor) to the next doses.}
All three use a value function, a second network that estimates how well the rest of an episode will go from a given state.
SAC, the second model-free baseline, learns like PPO but reuses each simulation from a replay buffer.
The last row shows what type of mechanistic model would fit each approach.}
\label{tab:methods}
\begin{tabularx}{\linewidth}{>{\raggedright\arraybackslash}p{2.6cm}>{\raggedright\arraybackslash}X>{\raggedright\arraybackslash}X>{\raggedright\arraybackslash}X}
\toprule
& PPO~\citep{schulman2017ppo} & Exact-model training~\citep{xu2022shac} & World-model training~\citep{Sutton_1991,ha2018worldmodels,janner2019mbpo,hafner2020dreamer,liao2026supermimic} \\
\midrule
In plain terms & Titrate by trial and error: try slightly different doses in many virtual patients and keep the changes that work & Run a sensitivity analysis of the mechanistic model at every step of treatment & First build a fast neural emulator of the mechanistic model, then run the sensitivity analysis on the emulator \\
\addlinespace[2pt]
What it learns from & The score of each simulated episode & The equations of the mechanistic model and their derivatives & Transitions simulated by the mechanistic model, used to fit the emulator (the world model) \\
\addlinespace[2pt]
How a dose is improved & Doses that scored better than the value function expected become more likely (likelihood-ratio gradient) & The change in potassium over the next 32 steps caused by a small change in dose is computed exactly, and the dose is moved in the direction that improves it (pathwise gradient) & As exact-model training, but the change is computed through the world model \\
\addlinespace[2pt]
Information per simulation & Low: one number per step says whether a random dose change helped & High: each step gives the direction of improvement for every dose & High, and each simulated transition is reused many times while fitting the world model \\
\addlinespace[2pt]
Typical failure & Slow, noisy learning that needs many simulations & Gradients that explode or vanish over long rollouts; useless if the model has hard switches & The policy exploits places where the world model is wrong \\
\addlinespace[2pt]
Mechanistic models it fits & Any model that runs forward in time with doses and meals as inputs & Smooth models that can restart from any body state and provide derivatives of their equations & Any model that can restart from any body state and solves reliably at extreme intakes and doses, or reports failure; no derivatives needed \\
\bottomrule
\end{tabularx}
\end{table}

\FloatBarrier

\section{Methods}
\subsection{Mechanistic Models}
\label{sec:mech}
\paragraph{\added{Potassium Homeostasis.}}
The model of \citet{stadt2022potassium} describes the dynamics of the state $y\in\mathbb{R}^5$ (potassium in the gut, plasma, interstitial fluid and muscle, and aldosterone) by
\begin{equation}
\dot y = f\big(y, u(t), d(t); \theta\big),
\label{eq:ode}
\end{equation}
where $u$ denotes the two doses we add, $d$ represents the external inputs (meal potassium intake and insulin), and $\theta\in\mathbb{R}^6$ are patient parameters.
Integrating Eq.~\eqref{eq:ode} over one control step $\Delta t$ with the doses held constant gives the transition map
\begin{equation}
y_{k+1} = F\big(y_k, u_k, d_{[t_k, t_{k+1}]}; \theta\big).
\label{eq:map}
\end{equation}
Plasma potassium is $K_{p,k} = y_{2,k}/V_p$, with plasma volume $V_p = 4.5$~L.
We implemented the published equations, parameters and protocols in one implementation in JAX~\citep{bradbury2018jax}, and this implementation reproduces the published fits and simulations (Appendix~\ref{app:valid}).
We call this simulator the \emph{exact model}, and a single evaluation of $F$ (one control step for one patient) a \emph{transition}.

\paragraph{\added{Type 1 Diabetes With an Insulin Pump.}}
\added{The UVA/Padova type 1 diabetes simulator, in its 2008 adult version~\citep{Kovatchev_2009, Dalla_Man_2007}, is widely used to evaluate insulin controllers in virtual patients before clinical trials.
It tracks glucose and insulin through 13 compartments, from the stomach and gut to plasma, liver and subcutaneous tissue, and each virtual adult is defined by 27 parameters.
The simulator is distributed as the Python package simglucose~\citep{xie2018simglucose}, together with a random meal generator and a noise model of the continuous glucose monitor (CGM).
We augmented the simulator with four rules of an insulin pump (Fig.~\ref{fig:relax}).
First, each dose is rounded to whole pulses of 0.05~U.
Second, insulin delivery is suspended for 30 minutes when CGM reading falls below 70~mg/dL.
Third, 15g of rescue carbohydrate is given when glucose falls below 70~mg/dL.
Fourth, the episode ends when glucose falls below 40 or rises above 450~mg/dL.
We report results both without these rules, for the simulator as published, and with them.
We call the simulator with these rules the \emph{hard simulator}: each rule is a step function, so the gradient through it is zero almost everywhere.
For comparison, we also built a \emph{relaxed simulator}. The \emph{relaxed simulator} produces the same states and scores as the hard simulator, simulating the same forward trajectories, but smooths each rule when derivatives are taken (Appendix~\ref{app:sg}).}

\subsection{Virtual Patients and Treatment Tasks}
\paragraph{\added{Potassium.}}
\changed{The potassium task is to keep plasma potassium near 4.2~mmol/L in virtual patients by dosing a potassium supplement and a drug that alters renal potassium secretion.}
Each virtual patient is defined by six parameters $\theta$, each drawn uniformly from its physiological range (Appendix~\ref{app:req}).
Three meals a day contain random amounts of potassium, with each meal bounded between 0.5 and 1.5 times one third of the daily intake, and insulin rises after each meal.
The supplement dose is constrained to $0 \le s \le s_{\max} = 144$~mEq/day and the secretion multiplier to $0.5 \le m \le 2$.
Each control step earns
\begin{equation}
r_k = \exp\!\left(-\frac{(K_{p,k+1}-K^\ast)^2}{0.3^2}\right) - c\,\frac{s_k}{s_{\max}} - c\,\big|\log_2 m_k\big|,
\label{eq:reward}
\end{equation}
with target $K^\ast = 4.2$~mmol/L and dose cost $c = 0.02$ unless stated otherwise; thus, a perfect step earns 1.
The \emph{treatment score} of an episode of $T$ steps is $\frac{1}{T}\sum_{k<\tau} r_k$, where $\tau$ is the first step with $K_p$ outside 3.0 to 6.0~mmol/L (or $T$).
The \emph{3-day task} uses 15-minute steps ($T = 288$).
The \emph{14-day task} uses hourly steps ($T = 336$), long enough to correct the slowly changing muscle potassium store.
The policy $u_k = \pi_\psi(o_k)$ observes only what a clinician could measure.
Its observation $o_k$ holds the last eight plasma potassium readings (noise SD 0.05~mmol/L), the time of day and its own previous doses, but never includes $\theta$.
An \emph{untreated} patient receives $s = 0$ and $m = 1$ throughout.
A \emph{treated} patient receives doses either from a policy or, when the world model is being tested, drawn at random each day.

\paragraph{\added{Glucose.}}
\added{The glucose task is to keep glucose between 70 and 180~mg/dL for three days (864 steps) in virtual adults with type 1 diabetes.
The policy sets the insulin rate between 0 and 5 times the patient's basal rate.
Meals are random and are not announced to the policy, which observes only the last 12 CGM readings and its own last 12 doses.
Each step earns the negative of the risk index of \citet{Magni_2007}, which is zero at 112.5~mg/dL and rises steeply towards low glucose.
Penalties are added for low glucose, rescue carbohydrates and early termination (Appendix~\ref{app:sg}).
\changed{Policies are scored on 512 three-day episodes of the 7 adults to which the training distribution was fitted, with meals not seen during training, and separately on the 3 held-out adults of the simulator.}
Each policy is scored by \emph{time in range}, the share of time with glucose between 70 and 180~mg/dL~\citep{Battelino_2019}.
Expressed as a fraction between 0 and 1, time in range serves as the \emph{treatment score} of the glucose task, so that both tasks are read on the same scale.}

\subsection{World Model and Training Methods}
\paragraph{World Model.}
The world model $g_\phi$ is a fully connected network with three hidden layers of 512 units (inputs and outputs are given in Appendix~\ref{app:nets}).
It predicts the normalized change of the state over one control step,
\begin{equation}
\hat y_{k+1} = \hat y_k + \delta \odot g_\phi\big(\hat y_k, u_k, \theta, \bar d_k, t_k\big),
\label{eq:wm}
\end{equation}
where $\bar d_k$ denotes the external inputs over the step, which the policy does not control, and $t_k$ is the time of day.
Errors compound when the world model is fed its own predictions, so we train it on windows of $K = 8$ consecutive self-fed steps,
\begin{equation}
\mathcal{L}(\phi) = \mathbb{E}\left[\frac{1}{K}\sum_{j=1}^{K} \Big\| \big(\hat y_{k+j} - y_{k+j}\big) \oslash \delta \Big\|^2 \right], \qquad \hat y_k = y_k,
\label{eq:wmloss}
\end{equation}
where the windows are drawn from simulated trajectories $(y_k, u_k, d_k)$.
An \emph{ensemble} averages the next states predicted by three world models trained with different seeds, at every step.

\paragraph{Training Methods.}
\emph{Exact-model training} and \emph{world-model training} maximize the same short-horizon objective~\citep{xu2022shac} (Table~\ref{tab:methods}).
From states $s_0$ drawn from a replay buffer, the policy acts for $H = 32$ steps, and
\begin{equation}
J_H(\psi) = \mathbb{E}_{s_0}\left[\sum_{h=0}^{H-1} \gamma^h c_h r_h + \gamma^H c_H V_\omega(s_H)\right], \qquad c_{h+1} = c_h\big(1 - p(K_{p,h+1})\big),\ c_0 = 1.
\label{eq:shac}
\end{equation}
Here $p(K) = \sigma\big((K-6)/0.05\big) + \sigma\big((3-K)/0.05\big)$ is a smooth probability of leaving the safe range, $\sigma$ is the logistic function, $\gamma = 0.99$, and $V_\omega$ is a value function that estimates the score beyond step $H$.
The two methods differ only in the dynamics: exact-model training rolls out the transition map $F$ (Eq.~\eqref{eq:map}), while world-model training rolls out $g_\phi$ (Eq.~\eqref{eq:wm}) with $\phi$ held fixed.
In both, $\nabla_\psi J_H$ is the pathwise gradient, obtained by backpropagating through all $H$ steps of the dynamics.
In world-model training, the policy collects 4 transitions per patient per iteration in the exact model, and $g_\phi$ is refitted to them with Eq.~\eqref{eq:wmloss}, so the world model stays accurate where the policy goes~\citep{liao2026supermimic,hafner2020dreamer}.
\added{On the diabetes simulator, the world model in world-model training starts from a fit to 100K transitions (out of 8.4M in total) designed for coverage.
Without them, the untrained policy's nearly constant insulin cannot be told apart from the unannounced meals.}
\emph{PPO}~\citep{schulman2017ppo} instead uses the likelihood-ratio gradient.
\emph{SAC}~\citep{haarnoja2018sac} is an off-policy model-free baseline.
It tests whether reusing simulations, without a model of the dynamics, accounts for the saving.
\emph{Surrogate-only training} replaces the exact model with a world model throughout.
The world model is fitted once to designed simulations and then held fixed.
The backpropagation objective (Eq.~\eqref{eq:shac}) and PPO (Eq.~\eqref{eq:ppo}) then run unchanged, so the only simulations are those used to fit the world model.
All settings are listed in Appendix~\ref{app:hyper}.

\subsection{Surrogate Training Data}
\label{sec:setup}
\label{sec:data}
A world model serves two purposes that require different data.
For policy training, it needs to be accurate along the states the policy visits, and world-model training fits it to exactly those (\emph{policy data}).
As a surrogate, it must reproduce the mechanistic model for any patient and protocol.
For this purpose, we fit the same network once to 1M transitions simulated for coverage, and call the result the \emph{surrogate world model}.
The simulations use random patients, daily intakes drawn log-uniformly from 10 to 450~mEq, skipped meals, some days with a continuous intake, and either no treatment or random daily doses (Appendix~\ref{sec:res-data}).
In a fifth of the episodes, insulin is held at a random constant level, so that insulin does not vary only together with meals.
\added{The surrogate data of the diabetes simulator likewise vary insulin independently of meals.
Every 1 to 6 hours, they switch between insulin patterns that range from no insulin to five times the basal rate.}
To test a world model as a surrogate, we run it autonomously for whole episodes of 256 held-out patients: it starts from the true initial state and predicts each next state from its own previous prediction, with no correction from the exact model.

\subsection{Evaluation}
\changed{We score every potassium policy on the exact model with 512 held-out virtual patients, drawn from the same parameter ranges as the training patients but never used in training.
We score every diabetes policy on the hard simulator by time in range.}
The four main training methods are run with five random seeds each, and variants with three.
We count every exact-model transition that a method computes, including every step of the 32-step rollouts in exact-model training.
The count ignores the derivatives that each of those steps also requires, which add to its cost; it therefore favours exact-model training, and the savings we report against it are lower bounds.
We regard two methods as reaching the same score when the 90\% confidence interval of the difference in their final scores lies within $\pm$1\% of exact-model training's score.

\section{Results}
\label{sec:results}
\subsection{Treatment Learning With Fewer Simulations}
\label{sec:res-cost}
\label{sec:res-switch}
\begin{table}[t]
\centering\small
\caption{\added{Final policies on both tasks: treatment score ($\uparrow$; 1 is perfect control) and simulations used ($\downarrow$).
Potassium: 512 held-out patients; no treatment scores 0.24. Type 1 diabetes: fraction of time with glucose in 70 to 180~mg/dL over 512 three-day episodes; basal insulin alone scores 0.21 to 0.23.
Mean $\pm$ standard error over 3 to 5 seeds; best value per column in bold. $^{\dagger}$Gradient through the relaxed simulator.}}
\label{tab:eff}
\resizebox{\linewidth}{!}{%
\begin{tabular}{lcccccc}
\toprule
& \multicolumn{3}{c}{Potassium homeostasis} & \multicolumn{3}{c}{Type 1 diabetes} \\
\cmidrule(lr){2-4}\cmidrule(lr){5-7}
Training method & transitions & 3-day task & 14-day task & transitions & without pump rules & with pump rules \\
\midrule
World-model training & 8.3M & $0.4831 \pm 0.0014$ & $0.7374 \pm 0.0001$ & 8.4M & $0.838 \pm 0.010$ & $0.835 \pm 0.009$ \\
Exact-model training & 73.8M & $0.4842 \pm 0.0014$ & $\mathbf{0.7378 \pm 0.0001}$ & 73.8M & $\mathbf{0.839 \pm 0.003}$ & $0.832 \pm 0.007^{\dagger}$ \\
\quad with the exact gradient (zero) & & & & 73.8M & & 0.245 (1 seed) \\
Surrogate-only training & \textbf{1.0M} & $\mathbf{0.4861 \pm 0.0005}$ & $0.7348 \pm 0.0002$ & \textbf{1.0M} & $0.817 \pm 0.011$ & $\mathbf{0.857 \pm 0.007}$ \\
PPO & 98.3M & $0.4753 \pm 0.0011$ & $0.7318 \pm 0.0005$ & 98.3M & $0.831 \pm 0.007$ & $0.812 \pm 0.015$ \\
SAC & 16.4M & $0.4820 \pm 0.0013$ & $0.7174 \pm 0.0013$ & 16.4M & $0.803 \pm 0.035$ & $0.742 \pm 0.072$ \\
\bottomrule
\end{tabular}}
\end{table}

World-model training matched the score of exact-model training in both tasks with 8.9 times fewer simulations, 8.3M against 73.8M (Table~\ref{tab:eff}; Fig.~\ref{fig:curves}; per-task curves in Appendix~\ref{app:curves}).
Its score was 0.2\% lower in the 3-day task and 0.05\% lower in the 14-day task.
\added{On the diabetes simulator, world-model training likewise matched exact-model training, with 8.4M against 73.8M transitions (Table~\ref{tab:eff}).}

World-model training reached the final score of PPO after 1.1M transitions in the 3-day task and 2.1M in the 14-day task, which is 90 and 46 times fewer than PPO used.
\added{On the diabetes simulator, world-model training reached PPO's final score with 62 and 29 times fewer simulations than PPO used, without and with pump rules, respectively.}
\changed{World-model training reached the final score of SAC after 7.2M transitions in the 3-day task and 1.1M in the 14-day task, which is 2.3 and 15 times fewer than SAC used.
On the diabetes simulator, world-model training passed SAC's mean final score at its first evaluation, at least 14 times sooner.}

\begin{figure}[t]
\centering
\includegraphics[width=\linewidth]{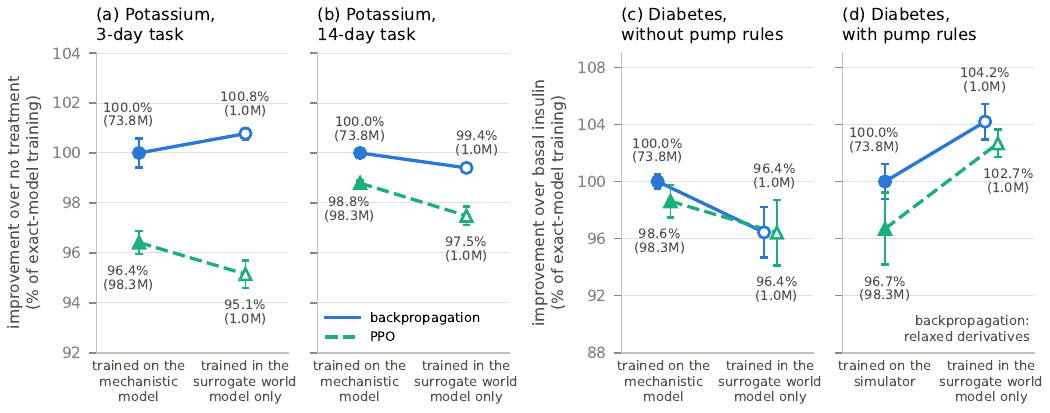}
\caption{\changed{Where the saving comes from, on both models.
Each line is one training algorithm, backpropagation or PPO, trained on the mechanistic model (left; relaxed derivatives in d) or in the surrogate world model only (right; 1M simulations in total).
Scores are rescaled from no treatment or basal insulin (0\%) to exact-model training (100\%); mean $\pm$ standard error over 3 to 5 seeds.}}
\label{fig:attr}
\end{figure}

\paragraph{\added{A Discontinuous Simulator.}}
\added{With pump rules, backpropagation through the simulator gave a zero gradient, so the policy never changed, and its treatment score stayed at 0.245 (Table~\ref{tab:eff}).
World-model training, whose world model learns only from transitions of this hard simulator, reached 0.835.
Exact-model training through the relaxed simulator reached 0.832, a comparable score (90\% confidence interval of the difference $[-0.018, +0.025]$).
The world model thus matched the relaxed simulator.
}

\paragraph{\added{Where the Saving Comes From.}}
\changed{To identify which part of world-model training yields the saving, we also used surrogate-only training, with no simulation beyond the 1M used to fit the surrogate world model (Fig.~\ref{fig:attr}a,~b).}
Trained this way, PPO scored within 0.7\% (3-day) and 0.9\% (14-day) of PPO trained on the exact model, which used 98.3M simulations.
\added{On the diabetes simulator, PPO trained in the surrogate world model alone scored 0.848 with pump rules and 0.817 without, compared with 0.812 and 0.831 on the simulator (Fig.~\ref{fig:attr}c,~d).}
The world model therefore accounts for the saving in simulations, for either kind of gradient.
The gradient accounts for the difference in score: in either model, backpropagating through the dynamics outperformed PPO by 0.8 to 2.9\% (further comparisons in Appendix~\ref{app:more}).

\paragraph{Clinical Outcomes of the Dosing Policies.}
\label{sec:res-clin}
\begin{figure}[t]
\centering
\includegraphics[width=\linewidth]{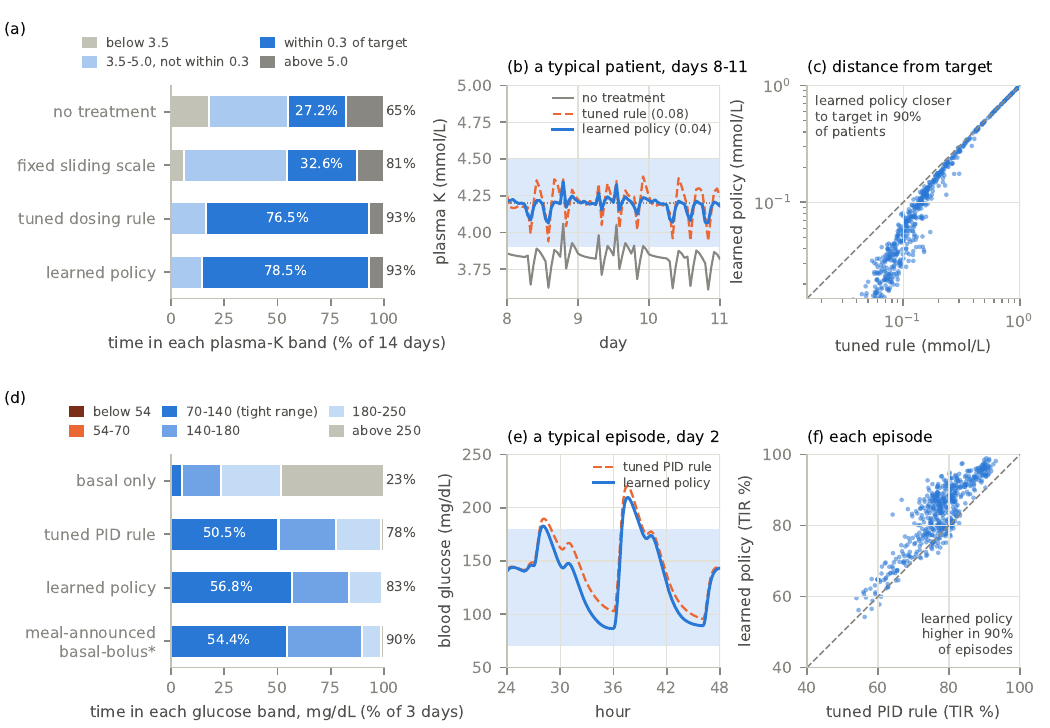}
\caption{\changed{Clinical outcomes of the learned policy (world-model training) against dosing rules that see the same measurements: potassium, 14-day task, 512 held-out patients (top); type 1 diabetes with pump rules, 512 three-day episodes (bottom).
(a,~d)~Share of time in each band; inside the dark blue segment, time near target (within 0.3~mmol/L; 70 to 140~mg/dL); on the right, time in the normal range (3.5 to 5.0~mmol/L; 70 to 180~mg/dL). $^{*}$Told the size of each meal in advance.
(b,~e)~The patient or episode with the median difference between the two. (c,~f)~One point per patient or episode, learned policy against the tuned rule.}}
\label{fig:clin}
\end{figure}

Treatment scores are abstract, whereas clinicians judge potassium control by the time spent in the normal range of 3.5 to 5.0~mmol/L.
We therefore measured, on the 14-day task, how long plasma potassium stayed in that range and how close it stayed to the 4.2~mmol/L target (Fig.~\ref{fig:clin}).
We compared the learned policy, the policy produced by world-model training, with two dosing rules of the kind used in hospitals (Appendix~\ref{app:rules}).
Untreated, patients spent 65\% of the 14 days in the normal range.
The sliding scale raised this to 81\%, and the tuned rule to 93\%, the same as the learned policy.
\changed{The learned policy differed from the tuned rule in how closely it held potassium to target: it was closer than the tuned rule in 90\% of patients, at a mean distance of 0.19 against 0.22~mmol/L (Fig.~\ref{fig:clin}c), and scored 0.737 against 0.677.
}

\added{
Clinicians judge glucose control by the time in range of 70 to 180~mg/dL and the time below 70~mg/dL~\citep{Battelino_2019}.
With pump rules, glucose stayed in range 83.5\% of the time under the learned policy, against 77.5\% under the tuned PID rule (Fig.~\ref{fig:clin}d).
The learned policy outperformed the PID rule in 90\% of episodes (Fig.~\ref{fig:clin}f).
It brought glucose down faster after meals (Fig.~\ref{fig:clin}e), at the cost of slightly more time below 70~mg/dL (0.08\% against 0.01\%).}

\subsection{The World Model as a Reusable Surrogate}
\paragraph{Accuracy of the Surrogate World Model.}
\label{sec:res-acc}
\begin{figure}[t]
\centering
\includegraphics[width=\linewidth]{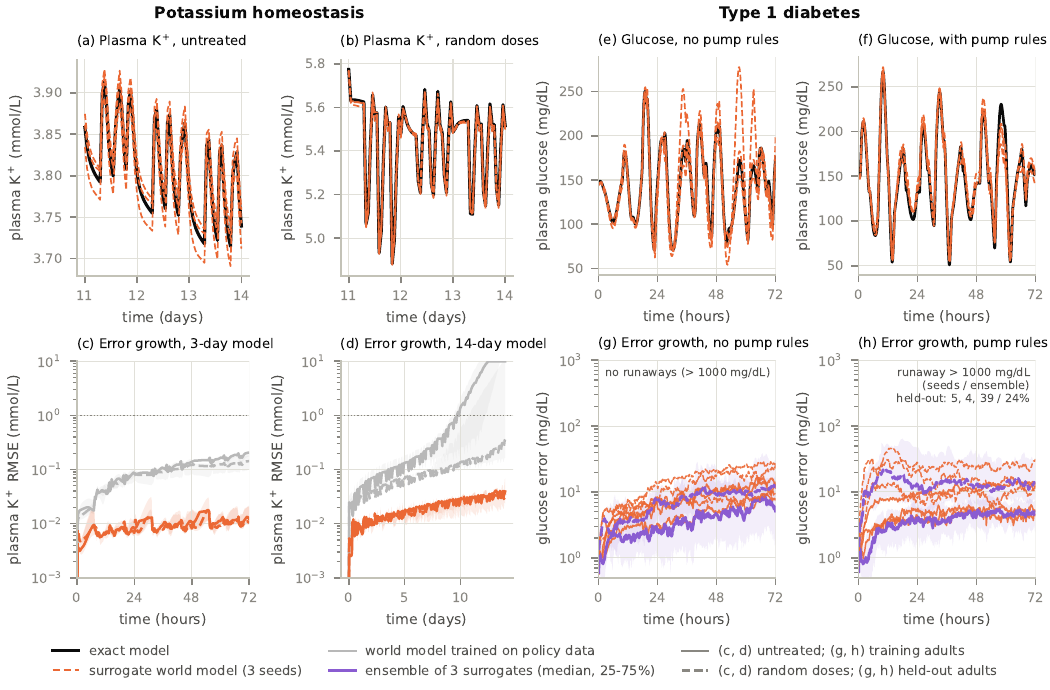}
\caption{The surrogate world model against the exact mechanistic model.
\changed{Each world model runs on its own from the true initial state, with no correction from the exact model.}
\added{(a,~b)~Plasma potassium of the median held-out patient, untreated and under random daily doses (three seeds, orange dashed). (c,~d)~Error against time for the 3-day and 14-day world models trained on policy data (gray) or as surrogates (orange).
(e,~f)~Glucose of the median training adult over three days. (g,~h)~Glucose error against time for single surrogates (orange) and an ensemble of three (violet) on training (solid) and held-out (dashed) adults; insulin from a proportional rule.}}
\label{fig:acc}
\end{figure}

Across all 256 patients, the surrogate world model's plasma-potassium error grew slowly with the length of the run.
\changed{After 14 days, the error was 0.04 to 0.07~mmol/L for untreated patients and 0.02 to 0.04~mmol/L under random daily doses, depending on the training seed (Fig.~\ref{fig:acc}d).}
Averaged over whole untreated episodes, the root mean-squared error was 0.023~mmol/L (ensembles of three in Appendix~\ref{app:acc-full}).
\changed{The surrogate world model also reproduced the published 14-day loading (400~mEq/day on days 3 to 6) and 50-day depletion (25~mEq/day) experiments to within 0.015 and 0.023~mmol/L, respectively (Fig.~\ref{fig:acc-full}k,l).
}
The surrogate world model simulates a 14-day episode for 512 patients 50 times faster than the exact model (Appendix~\ref{app:speed}).

\added{On the diabetes simulator, we ran the surrogate world models autonomously for three days while a proportional rule dosed insulin.
On the training adults, an ensemble of three had errors of 8.3 and 5.8~mg/dL without and with pump rules, below the 11.5~mg/dL noise of the glucose monitor (Fig.~\ref{fig:acc}e--h).
On the three held-out adults with pump rules, however, a quarter of the ensemble's runs diverged, predicting implausible glucose levels above 1{,}000~mg/dL.
}

\paragraph{Parameter Inference.}
\label{sec:res-reuse}
\begin{table}[t]
\centering\small
\caption{\changed{Recovering patient parameters from three days of measurements through the exact model or an ensemble of three surrogate world models; $R^2$ across 256 held-out patients (1 is perfect, below 0 worse than the population mean).
Bound: the smallest standard deviation any estimate can reach (Cram\'er--Rao, median over 16 patients), for potassium from the measurements alone as a fraction of the parameter's range, and for diabetes together with the population distribution as a fraction of the population's standard deviation.}
\added{Diabetes rows: three clinical summaries, then the best-recovered parameters.}}
\label{tab:inverse}
\footnotesize
\begin{minipage}[t]{0.485\linewidth}
\centering
\begin{tabular*}{\linewidth}{@{\extracolsep{\fill}}lccc}
\toprule
\multicolumn{4}{l}{\textbf{Potassium homeostasis}} \\
& \multicolumn{2}{c}{$R^2$ $\uparrow$} & bound $\downarrow$ \\
\cmidrule(lr){2-3}\cmidrule(lr){4-4}
Parameter & exact & ensemble & \\
\midrule
filtration & 0.29 & 0.29 & 0.31 \\
secretion & 0.48 & 0.47 & 0.31 \\
gut signal & 0.78 & 0.78 & 0.14 \\
insulin effect & 0.55 & 0.53 & 0.02 \\
aldosterone sensitivity & $-0.31$ & $-0.36$ & 0.41 \\
daily intake & 0.72 & 0.74 & 0.08 \\
\midrule
fit time, 256 patients & 53 min & 5 min & \\
\bottomrule
\end{tabular*}
\end{minipage}\hfill
\begin{minipage}[t]{0.485\linewidth}
\centering
\begin{tabular*}{\linewidth}{@{\extracolsep{\fill}}lccc}
\toprule
\multicolumn{4}{l}{\textbf{Type 1 diabetes}} \\
& \multicolumn{2}{c}{$R^2$ $\uparrow$} & bound $\downarrow$ \\
\cmidrule(lr){2-3}\cmidrule(lr){4-4}
Parameter or summary & exact & ensemble & \\
\midrule
daily basal insulin & 0.88 & 0.89 & 0.08 \\
glucose drop per 1~U insulin & 0.84 & 0.87 & 0.07 \\
rise after a 50g meal & 0.81 & 0.75 & 0.12 \\
insulin-dependent uptake $V_{mx}$ & 0.67 & 0.68 & 0.25 \\
body weight & 0.59 & 0.59 & 0.24 \\
other 26 fitted values & & & \\
\midrule
fit time, 256 patients & 39 min & 2.7 min & \\
\bottomrule
\end{tabular*}
\end{minipage}
\end{table}

Fitting a mechanistic model to an individual's measurements turns it into a patient-specific model, for example to estimate kidney function or hormone sensitivity from routine laboratory values.
We tested whether the surrogate world model can serve this purpose in place of the mechanistic model.
The ensemble recovered every parameter as well as the exact model did, within 0.05 in $R^2$ (Table~\ref{tab:inverse}), and fitting all 256 patients took 5~min instead of 53~min (Appendix~\ref{app:psd}).
\added{On the diabetes simulator, both recovered the quantities by which a clinician doses, with $R^2$ of 0.75 to 0.89: the daily basal insulin, the glucose drop per unit of insulin and the rise after a meal.}

\begin{table}[t]
\centering\small
\caption{\changed{Reusing one surrogate world model, fitted once to 1.0M transitions, for four new goals without new transitions; exact-model training takes 73.8M new transitions per goal.
Scores are on the exact model for 512 patients or episodes per goal.
Type 1 diabetes: mean score per step of each goal's own task (0 is best), not time in range; on the original goal, surrogate-only training trailed by 0.008.
Mean $\pm$ standard error over 3 seeds; exact-model training: one seed. $^{\dagger}$Gradient through the relaxed simulator.}}
\label{tab:reuse}
\input{table_reuse.tex}
\end{table}

\paragraph{New Treatment Goals.}
\label{sec:res-goals}
Table~\ref{tab:reuse} reports surrogate-only training for four tasks, each differing from the 14-day task in one respect, and compares each with exact-model training on the same task (one seed).
All four surrogate-only policies came within 0.4\% of exact-model training on the same task, without any new simulation.
\added{\changed{On the diabetes simulator with pump rules, as in the potassium tasks,} one surrogate world model trained policies for four new goals without further simulation.
\changed{In all four, surrogate-only training stayed as close to exact-model training as on the original goal, or closer (without pump rules, Appendix~\ref{app:sg}).}
}

\section{Discussion}
\label{sec:disc}
\paragraph{When the Method Pays Off.}
SuperDose reduces simulation requirements by reusing each mechanistic-model transition to fit a world model that can then be queried repeatedly during policy training. 
The resulting reduction in simulations matters most for mechanistic models that are computationally expensive or difficult to differentiate. 
Although our potassium model is inexpensive to simulate, many physiological models involve spatially distributed systems, nonlinear solves, or legacy numerical code and may require seconds or longer per simulation. 
For such models, reductions in simulation count can translate into substantial computational savings. 
World-model training also requires no derivatives of the mechanistic model. 
\changed{On the diabetes simulator, the} world model learned useful gradients from simulated transitions alone and supported policies comparable to those trained using a manually relaxed simulator.

\paragraph{Designing the Training Data.}
A world model is reliable only over situations represented adequately in its training data.
Coverage requires not only spanning relevant states and inputs, but also separating inputs that normally covary. 
In the potassium model, for example, varying insulin independently of meals was necessary to reproduce experiments in which these inputs were manipulated separately. 
Training data should also include a wider range of treatment inputs than the policy is expected to use, because policies may otherwise exploit inaccuracies near the boundaries of the training distribution. 
These considerations are particularly important when a world model is intended as a general surrogate rather than solely for policy training. 
Consequently, the protocol used to generate surrogate training data should be regarded as part of the model and reported accordingly.

\section{Limitations}
The primary advantage demonstrated here is computational efficiency rather than improved treatment performance: world-model training generally approached the final scores of exact-model training while using fewer mechanistic-model simulations. 
Although the surrogate accurately reproduced the potassium model across the tested protocols, some three-day diabetes rollouts for held-out virtual adults diverged, and ensemble disagreement did not reliably identify all such failures \changed{(area under the ROC curve 0.64 to 0.94)}. 
Policies optimized entirely within a surrogate may also exploit its errors, particularly when treatment objectives drive the system toward poorly represented states. 
Mechanistic-model validation therefore remains important when the world model is used for new populations or treatment objectives. 
The training-data design was developed partly through unsuccessful preliminary designs, so its reported simulation cost understates the cost of developing the final surrogate. 
Finally, both applications involve virtual patients: the potassium treatments are idealized, and neither the learned policies nor the inferred patient-specific parameters have been evaluated using clinical data.

\section{Conclusion}
SuperDose enables treatment policies to be learned with substantially fewer mechanistic-model simulations, matching direct model-based training with up to 8.9-fold fewer simulations and PPO and SAC with 29--90-fold and 2.3--15-fold fewer simulations, respectively. 
SuperDose remained effective when simulator gradients were unavailable, including for an insulin-pump model with discrete rules. 
Beyond treatment learning, world models trained on randomized simulations accurately reproduced physiological trajectories, supported patient-parameter inference, and enabled optimization for new treatment objectives without further mechanistic simulation. 
Thus, a single learned world model can support prediction, inference, and treatment optimization, extending the utility of computationally intensive physiological models.

\section*{Funding}
This work was supported by a Natural Sciences and Engineering Research Council of Canada (NSERC) Discovery Grant (RGPIN-2025-03958).

\section*{Data and Code Availability}
The code will be shared on GitHub at \href{https://www.github.com/bing1100/SuperDose}{SuperDose}.
All data in this study are simulated and can be regenerated with the code.

\bibliographystyle{plainnat}
{\small\bibliography{references}}

\clearpage
\appendix

\section{Model Validation and Training Setup}
\label{app:setup}

\subsection{Agreement With the Published Model}
\label{app:valid}
\begin{figure}[!ht]
\centering
\includegraphics[width=\linewidth]{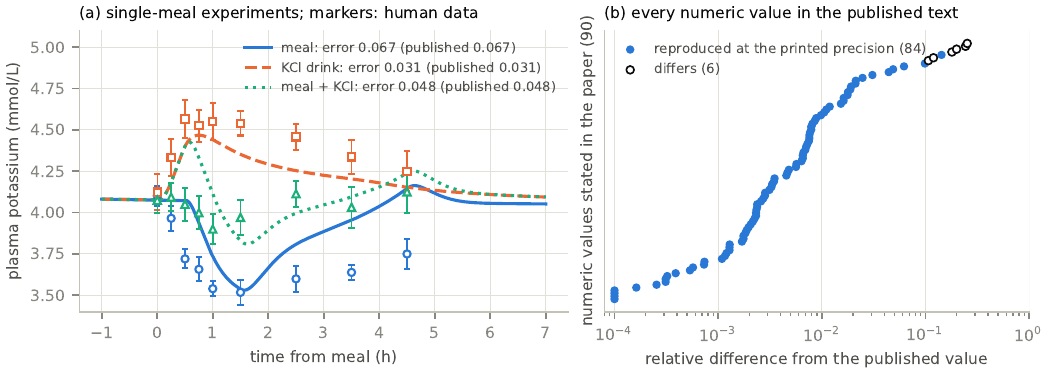}
\caption{Our implementation against the published potassium model.
(a)~Plasma potassium in the three single-meal experiments, with the human data of \citet{preston2015kaliuretic} (markers, mean $\pm$ SE) and the normalized error of our fit and of the published one.
(b)~Relative difference between each numeric value stated in \citet{stadt2022potassium} and the same quantity computed with our implementation, sorted.}
\label{fig:valid}
\end{figure}

We validated our implementation of the potassium model against the published model in three ways.
First, its trajectories agreed with an independent NumPy transcription of the published MATLAB code, solved with a stiff adaptive solver, to a relative difference of $2.4\times10^{-7}$.
Second, it reproduced the published fits to the human single-meal data~\citep{preston2015kaliuretic}, with normalized errors of 0.067, 0.031 and 0.048, agreeing with the published values to three digits (Fig.~\ref{fig:valid}a).
Third, of the 90 numeric values stated in the text and tables of \citet{stadt2022potassium}, 84 were reproduced at the printed precision (Fig.~\ref{fig:valid}b).
The remaining six differ by 10 to 25\%. One is a parameter that the published code derives differently from the value in its table, and five are summary percentages of simulations whose exact definition is not given in the text.
Two non-smooth switches in the equations are smoothed, which changes plasma potassium by less than 0.002~mmol/L.
\added{This smoothing is part of every simulation, so the potassium model is smooth throughout.}

\FloatBarrier
\Needspace{18\baselineskip}
\subsection{Requirements for the Mechanistic Model and Virtual Patients}
\label{app:req}
\paragraph{Requirements for the Mechanistic Model.}
The three training methods place different requirements on the mechanistic model (Table~\ref{tab:methods}).
All training methods require the transition map $F$ on the time scale of treatment, with doses and external inputs that may change from step to step.
A model that computes only steady states must therefore first be placed inside a dynamic model.
All training methods also require the goal of treatment to be expressed as a formula of model outputs (Eq.~\eqref{eq:reward}), so that any simulated or predicted state can be scored.
World-model training additionally requires that $F$ can be restarted from any given state, and that the model equations be solved reliably far from normal physiology or failure be reported.
A world model used for treatment must predict the responses to extreme doses and intakes, such as the published 400~mEq/day potassium-loading experiment, so its training data deliberately include intakes up to 450~mEq/day.
A solver tuned only for normal conditions can stall at such inputs, or return an incorrect state without warning, and the world model would then learn that error.
Exact-model training requires the derivatives $\partial F/\partial y$ and $\partial F/\partial u$, obtained from automatic differentiation or an adjoint solver, and smooth equations.
World-model training requires only simulated transitions and not these derivatives, so the mechanistic model can be used as published, e.g., as MATLAB code with its own solver, without being rewritten in a framework that computes derivatives.
\added{The hard diabetes simulator tests the case in which these derivatives exist but are zero almost everywhere.}

\paragraph{Virtual Patients.}
The six parameters are glomerular filtration (0.5 to 1.3 times normal), capacity for distal potassium secretion (0.6 to 1.5 times normal), the strength of the gut signal, the insulin effect, aldosterone sensitivity, and daily potassium intake (45 to 110~mEq).
Patients whose untreated steady-state $K_p$ lies outside 3.3 to 5.8~mmol/L are excluded.

\paragraph{Potassium Model and Task.}
\moved{The doses are represented as an oral potassium supplement $s$ and a multiplier $m$ on kidney potassium secretion.
Insulin and aldosterone increase potassium uptake into cells, whereas aldosterone and a gut signal elevate renal secretion.
The task represents the maintenance of plasma potassium within range in patients prone to low or high potassium, such as those with reduced kidney function or those receiving diuretics.
The supplement represents oral potassium chloride, and the secretion multiplier is an idealized stand-in for drugs that raise or lower renal potassium secretion, such as potassium-wasting diuretics and mineralocorticoid antagonists; its effect is not fitted to drug data.}

\FloatBarrier
\Needspace{30\baselineskip}
\subsection{Training Settings}
\label{app:hyper}
\paragraph{Exact Model.}
\moved{We integrate by means of the fourth-order Runge--Kutta method using substeps of 1-minute or 2-minutes.}
\paragraph{World Model.}
\moved{The scale $\delta$ is the 90th percentile of $|y_{k+1}-y_k|$ for each state variable in the training data.}
\paragraph{Value Function.}
The value function is fitted to TD($\lambda$) targets along the same rollouts, $R_h = r_h + \gamma\,(1-p_{h+1})\big[(1-\lambda)V_\omega(s_{h+1}) + \lambda R_{h+1}\big]$, with $R_H = V_\omega(s_H)$ and $\lambda = 0.95$.
\paragraph{PPO.}
The policy outputs the mean of a Gaussian over doses; the exact model is run with sampled doses, and
\begin{equation}
\mathcal{L}^{\mathrm{clip}}(\psi) = \mathbb{E}_k\left[\min\big(\rho_k \hat A_k,\ \operatorname{clip}(\rho_k, 1-\epsilon, 1+\epsilon)\,\hat A_k\big)\right], \qquad \rho_k = \frac{\pi_\psi(u_k \mid o_k)}{\pi_{\psi_{\mathrm{old}}}(u_k \mid o_k)},
\label{eq:ppo}
\end{equation}
is maximized, with $\epsilon = 0.2$ and advantages $\hat A_k$ from generalized advantage estimation.
Because this gradient requires no derivatives of the transition map $F$, PPO can train on any simulator.
However, PPO estimates how to change the doses only from how the sampled doses correlate with the scores they earn, so its gradient estimate is noisier than the pathwise gradient, and it needs more simulations.
\paragraph{SAC.}
SAC stores every exact-model transition in a replay buffer and fits a Q-function to it, reusing each transition about 32 times, and it moves the policy towards doses with a higher Q-value.

\begin{table}[!ht]
\centering\small
\caption{Training settings.
Learning rates were chosen from $\{10^{-4}, 3\times10^{-4}, 10^{-3}\}$ by treatment score on the 3-day task (seed 0) and reused unchanged for the 14-day task.
All runs used one NVIDIA RTX 3090.}
\label{tab:hyper}
\begin{tabularx}{\linewidth}{>{\raggedright\arraybackslash}p{4.2cm}>{\raggedright\arraybackslash}X}
\toprule
Setting & Value \\
\midrule
Parallel virtual patients & 1{,}024 (SAC: 256) \\
Discount, $\lambda$ for value targets & 0.99, 0.95 (all methods) \\
Exact-model and world-model training & 2{,}000 iterations; 32-step rollouts; policy learning rate $10^{-3}$ (Adam, gradient norm clipped at 1); 4 steps collected per patient per iteration; 64 warm-up steps per patient \\
World model & Adam, learning rate $10^{-3}$. World-model training: 8 updates per iteration on batches of 1{,}024 windows of 8 steps; replay buffer of 512 steps per patient. Surrogate: 20{,}000 updates on batches of 1{,}024 windows \\
PPO & 1{,}500 iterations of 64 steps per patient; 4 epochs of 8 minibatches; clip 0.2; learning rate $3\times10^{-4}$; initial action SD $e^{-1}$. Budget check: 4{,}500 iterations (3 seeds). Surrogate-only: unchanged settings, 1{,}500 iterations \\
SAC & Q-networks see the same inputs as the value function of the other methods, plus the doses. 64{,}000 iterations of one step per patient; replay buffer of 1M transitions; 8 updates per iteration on batches of 1{,}024; learning rate $10^{-3}$ (Adam); target-network rate 0.005; entropy weight tuned to a target entropy of $-2$; 40 iterations of random doses first; Q-networks 2 layers of 256, ReLU \\
Exact-model transitions & PPO: $1{,}500 \times 1{,}024 \times 64 = 98{,}304{,}000$.
SAC: $64{,}000 \times 256 = 16{,}384{,}000$.
Exact-model training: $2{,}000 \times 1{,}024 \times (32 + 4) + 65{,}536 = 73{,}793{,}536$.
World-model training: $2{,}000 \times 1{,}024 \times 4 + 65{,}536 = 8{,}257{,}536$.
Surrogate-only training: 2{,}977 simulated episodes of 336 steps $= 1{,}000{,}272$ (14-day); about 3{,}470 episodes of 288 steps (3-day) \\
\bottomrule
\end{tabularx}
\end{table}

\FloatBarrier
\Needspace{18\baselineskip}
\subsection{Network Inputs and Outputs}
\label{app:nets}
Table~\ref{tab:io} lists the inputs and outputs of each network.
The policy sees only measurable quantities and never the patient's parameters.
The world model and the value function are used only during training, so they may see the full state and the patient's parameters.
\moved{In the potassium task, mean plasma insulin is included in $\bar d_k$ as the patient's own insulin rises after each meal.
However, in the type 1 diabetes task, as the patient produces no insulin, insulin is in the dose $u_k$ and $\bar d_k$ is the carbohydrate eaten in each minute of the step.}

\begin{table}[!ht]
\centering\small
\caption{Inputs and outputs of the networks in this work.
All are fully connected networks.
Numbers of inputs in parentheses.}
\label{tab:io}
\begin{tabularx}{\linewidth}{>{\raggedright\arraybackslash}p{2.3cm}>{\raggedright\arraybackslash}X>{\raggedright\arraybackslash}p{3.4cm}>{\raggedright\arraybackslash}p{2.5cm}}
\toprule
Network & Inputs & Outputs & Size and training \\
\midrule
World model (this work) & (18) five state variables (potassium in gut, plasma, interstitial fluid and muscle; aldosterone) and plasma potassium minus 4.2; the two doses; the six patient parameters; mean meal potassium intake and mean insulin over the coming step; time of day (sine, cosine) & change in each of the five state variables over one control step & 3 hidden layers of 512 units, each followed by SiLU activation; squared error of 8 consecutive self-fed predictions \\
\addlinespace
Policy (this work) & (40) for each of the last 8 control steps: measured plasma potassium minus 4.2 (noise SD 0.05~mmol/L), time of day (sine, cosine), the two doses given & the two doses for the next step (in PPO, the mean of a Gaussian) & 2 layers of 256, tanh \\
\addlinespace
Value function (this work) & (17) the state, patient and intake inputs of the world model, and the fraction of the episode left & expected score over the rest of the episode & 2 layers of 256, tanh \\
\bottomrule
\end{tabularx}
\end{table}

\FloatBarrier
\Needspace{18\baselineskip}
\section{Further Results of Policy Training}
\label{app:results}

\subsection{Training Curves for Each Task}
\label{app:curves}
\begin{figure}[!ht]
\centering
\includegraphics[width=\linewidth]{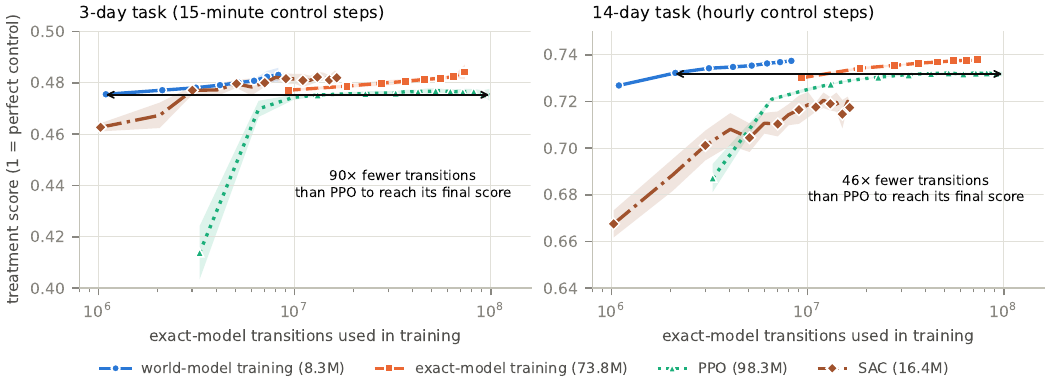}
\caption{Treatment score of the policy against the exact-model transitions used in training, for each task in its own units (1 is perfect control; mean of 5 seeds, shaded $\pm$1 SD).
No treatment scores 0.237 (3-day) and 0.242 (14-day).
The arrow spans from the first evaluation at which the mean world-model curve reached PPO's mean final score to the 98.3M transitions that PPO used.}
\label{fig:curves2}
\end{figure}

Figure~\ref{fig:curves2} shows the training curves of Fig.~\ref{fig:curves} for each task separately, in the units of the treatment score.
\added{Table~\ref{tab:eff-k} gives the wall-clock training time of each method on the potassium tasks.}
When we state that world-model training reached another method's final score after $N$ transitions, $N$ is the transition count at the first evaluation at which the mean score of world-model training over seeds was at least that method's mean final score.
\added{On the diabetes simulator, this rule uses the value of the training objective rather than time in range, since the objective is what all methods maximize.}
PPO had converged: tripling its budget to 295M transitions raised its score by 0.5\% and 0.1\%.
\moved{SAC's policies also allowed 11\% (3-day) and 14\% (14-day) of patients to leave the safe range of 3 to 6~mmol/L, compared with 0.2 to 0.4\% for the methods that backpropagate through the dynamics.}
\moved{The 90\% confidence intervals of the differences, $[-0.0048, +0.0026]$ and $[-0.0006, -0.0002]$, lie within the respective 1\% margins of 0.0048 and 0.0074, the first only just.}

\begin{table}[!ht]
\centering\small
\caption{Treatment score of the final policies on the treatment task (keep plasma potassium near 4.2~mmol/L; $\uparrow$; 1 is perfect control; mean $\pm$ standard error over 5 seeds, 512 held-out patients), wall-clock training time with three runs sharing one GPU, and exact-model transitions used ($\downarrow$; exact counts in Appendix~\ref{app:hyper}).
Best value per column in bold.
For reference, no treatment scores 0.237 (3-day) and 0.242 (14-day).}
\label{tab:eff-k}
\resizebox{\linewidth}{!}{%
\begin{tabular}{lccccc}
\toprule
& \multicolumn{2}{c}{3-day task} & \multicolumn{2}{c}{14-day task} & \\
\cmidrule(lr){2-3}\cmidrule(lr){4-5}
Training method & score $\uparrow$ & wall clock & score $\uparrow$ & wall clock & transitions $\downarrow$ \\
\midrule
World-model training & $0.4831 \pm 0.0014$ & \textbf{8.7 min} & $0.7374 \pm 0.0001$ & \textbf{10.8 min} & \textbf{8.3M} \\
Exact-model training & $\mathbf{0.4842 \pm 0.0014}$ & 16.4 min & $\mathbf{0.7378 \pm 0.0001}$ & 30.0 min & 73.8M \\
SAC & $0.4820 \pm 0.0013$ & 18.7 min & $0.7174 \pm 0.0013$ & 24.6 min & 16.4M \\
PPO & $0.4753 \pm 0.0011$ & 14.9 min & $0.7318 \pm 0.0005$ & 25.0 min & 98.3M \\
\bottomrule
\end{tabular}}
\end{table}

\FloatBarrier
\Needspace{18\baselineskip}
\subsection{Further Comparisons of the Trained Policies}
\label{app:more}
\changed{On the potassium model, the learned policies came close to the best treatment we could compute.}
An optimizer that knows the patient and the meals scored only 3.4\% higher than the policy from world-model training, which observes only noisy plasma potassium readings.
Without being told which patient it treats, that policy brought nearly every patient to within 0.03~mmol/L of target over the last four days.
\added{On the diabetes simulator, the same kind of optimizer scored 0.13 to 0.15 higher than the learned policy, which is not told when meals occur; basal-bolus therapy, which is told the meals, closed most of that gap (Fig.~\ref{fig:clin}d).}
World-model and exact-model training remained comparable with each other, and ahead of PPO, on 512 patients whose filtration lay 20\% below the training range.
\added{On three virtual adults held out from the diabetes simulator, the main methods scored 0.68 to 0.72, in the same order as on the training adults.}
\changed{Because both models are cheap to simulate in our implementations, the saving in wall-clock time was smaller than the saving in simulations: world-model training was 1.9 to 2.8 times faster than exact-model training.
Surrogate-only training with backpropagation, using 1M simulations in total, scored within 0.4\% of the best trained method on potassium (Appendix~\ref{app:offline}), and between 0.022 below and 0.025 above exact-model training on the diabetes simulator.}

\FloatBarrier
\Needspace{18\baselineskip}
\subsection{Dosing Rules and Further Clinical Outcomes}
\label{app:rules}
The first is a fixed sliding scale, modelled on the tiered potassium replacement protocols that nurses follow in intensive care~\citep{Conley_2021}: it gives 60 or 20~mEq/day of supplement below 3.5 or 4.0~mmol/L, respectively, and raises secretion 1.5- or 2-fold above 5.0 or 5.5~mmol/L, respectively.
The second is a tuned rule that doses in proportion to the distance from target, as computerized potassium protocols do~\citep{Hoekstra_2010}; we chose its three settings by grid search on training patients.
Both rules act on the mean of the last four readings, and neither is learned.
The policies from exact-model training, PPO and surrogate-only training were within 0.1 percentage points of the learned policy on every outcome.
The 3-day task gave the same picture: the tuned rule matched the learned policy in time in range (84\%) and scored 0.464 against 0.482.
\moved{The remaining 7\% was spent above 5.0~mmol/L by patients who started high, and every method lowered their potassium at the same rate.}
\added{The margin was similar without pump rules and smaller (1.3 to 2.5 percentage points) on the held-out adults.
\moved{For glucose, the dosing rule is a proportional-integral-derivative (PID) rule on the glucose monitor's readings, the type of algorithm used in commercial insulin pumps~\citep{Steil_2013}.
Its four settings were chosen by grid search on training patients.}
Basal-bolus therapy, which is told the size of each meal in advance, reached 89.6\%.}

\FloatBarrier
\Needspace{18\baselineskip}
\section{Accuracy, Speed and Training Data of the Surrogate World Model}
\label{app:surrogate}

\subsection{All Outputs of the Potassium Surrogate}
\label{app:acc-full}
\begin{figure}[!ht]
\centering
\includegraphics[width=\linewidth]{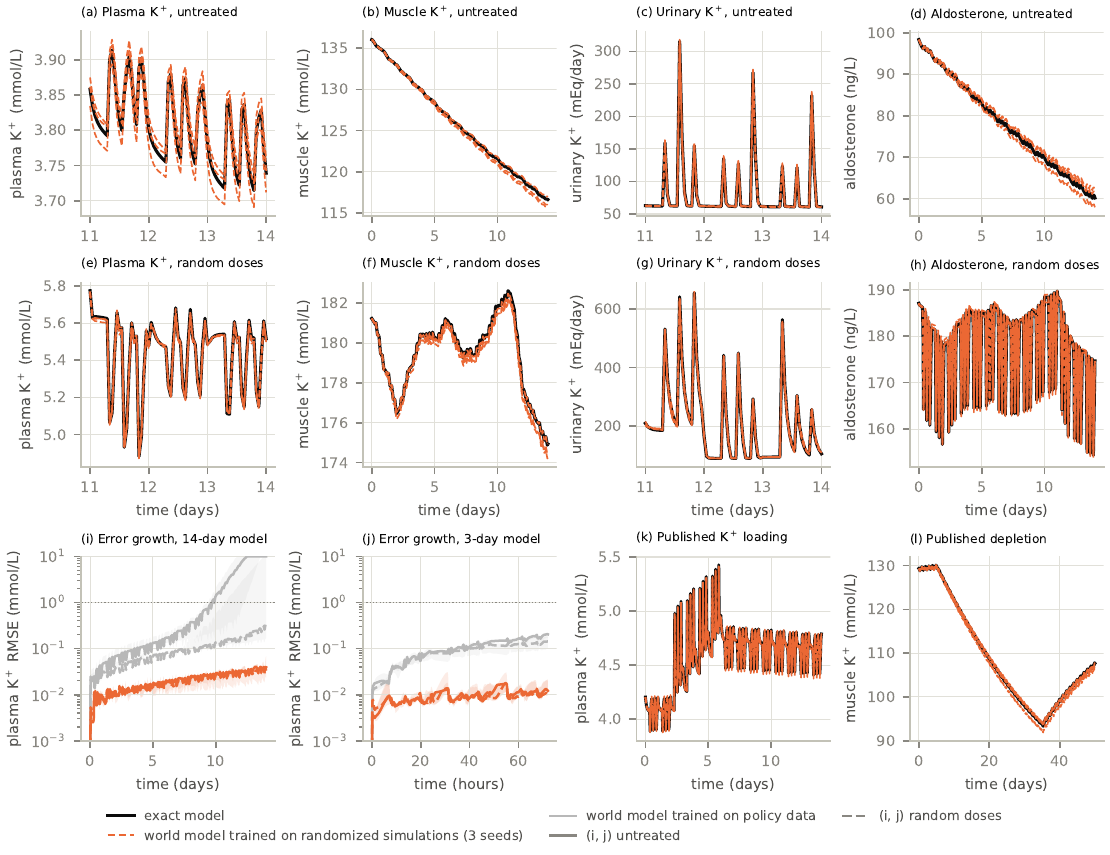}
\caption{The surrogate world model against the exact mechanistic model.
Every world-model trajectory is the surrogate world model run on its own from the true initial state, feeding back its own predictions with no correction from the exact model.
(a--h)~The four model outputs for the held-out patient whose plasma-potassium root mean square error (RMSE) is the median over 256 held-out patients, untreated (a--d) and with doses drawn at random each day (e--h); three training seeds (orange, dashed).
Fast variables are shown for days 11 to 14, the end of the rollout.
(i,~j)~Plasma-potassium RMSE over 256 held-out patients against rollout length, for world models trained on policy data (gray) and the surrogate world model (orange); median and range over three seeds.
(k,~l)~The published potassium loading and depletion experiments of \citet{stadt2022potassium}, rerun through the world model.
The world model simulates these episodes 27 to 50 times faster than the exact model (Appendix~\ref{app:speed}).}
\label{fig:acc-full}
\end{figure}

\added{Figure~\ref{fig:acc-full} shows the potassium results that the main-text figure leaves out: all four model outputs for the median held-out patient, and the published depletion experiment.}
\moved{Additionally, for the potassium model, we report the fractional mean square error $\sum_i(\hat y_i - y_i)^2 / \sum_i (y_i - \bar y)^2$, where $y_i$ and $\hat y_i$ are the plasma potassium of the exact model and of the world model, respectively, $i$ runs over all steps of all episodes, and $\bar y$ is the mean of $y_i$.
Averaged over whole untreated episodes, the fractional mean square error was 0.10\% (14-day) and 0.02\% (3-day).}
\moved{Figure~\ref{fig:acc-full}a--h shows one held-out patient, the one whose plasma-potassium RMSE was the median over 256 held-out patients (plasma potassium also in Fig.~\ref{fig:acc}a,b).
Over 14 days, the surrogate world model tracked all four model outputs, both untreated and under random daily doses.
The four outputs are plasma potassium, muscle potassium, urinary potassium excretion and aldosterone.}

\moved{Ensembling three surrogate world models trained with different seeds, and averaging their predictions at every step, reduced the error on untreated patients from 0.023 to 0.009~mmol/L.
The disagreement among the three models also flagged unreliable predictions: it identified runs with errors above 0.1~mmol/L with an area under the ROC curve of 0.985 (14-day) and 0.995 (3-day).}

\FloatBarrier
\Needspace{18\baselineskip}
\subsection{Simulation Speed}
\label{app:speed}
Table~\ref{tab:speed} compares the time to simulate the exact potassium model and the surrogate world model on one GPU, for single transitions and whole episodes.

\begin{table}[!ht]
\centering\small
\caption{Time to simulate, exact potassium model against the surrogate world model, on one GPU.
Speed-up is the exact model's time divided by the world model's.
The exact model uses fourth-order Runge--Kutta with 1-minute (3-day task) or 2-minute (14-day task) substeps.}
\label{tab:speed}
\input{table_speed.tex}
\end{table}

\FloatBarrier
\Needspace{12\baselineskip}
\subsection{Steady-State Surrogates}
\label{app:steady}
A steady-state surrogate and a dynamic world model address different questions. The former maps a patient's parameters to an endpoint, whereas the latter predicts time courses, so that treatment protocols, parameter inference from time series and control can run through it.
For a question about steady states alone, the steady-state surrogate is the better tool.
A network in the style of \citet{layton2026surrogate}, trained on 4{,}096 exact steady-state solutions, predicted steady-state plasma potassium with a fractional error of 0.02\%.
Generating these solutions cost as much GPU time as about 12K hourly transitions.
Running a dynamic model forward is a poor way to reach a steady state, because muscle potassium settles over months: even the exact model, run for 90 days, had not reached it.

\FloatBarrier
\Needspace{18\baselineskip}
\subsection{Ablation of the Surrogate Data Recipe}
\label{sec:res-data}
The world model fitted during world-model training is accurate only where the policy goes.
Replaying each trained policy inside its own world model reproduced the true treatment scores within 0.011 (1.4\%).
\changed{Untreated patients, who receive no doses, pass through states that well-treated patients never reach. As such, when trained on policy data alone, the world model's error grew quickly, and the 14-day version diverged after about ten days (Fig.~\ref{fig:acc}c,~d, gray).}

\begin{figure}[t]
\centering
\includegraphics[width=\linewidth]{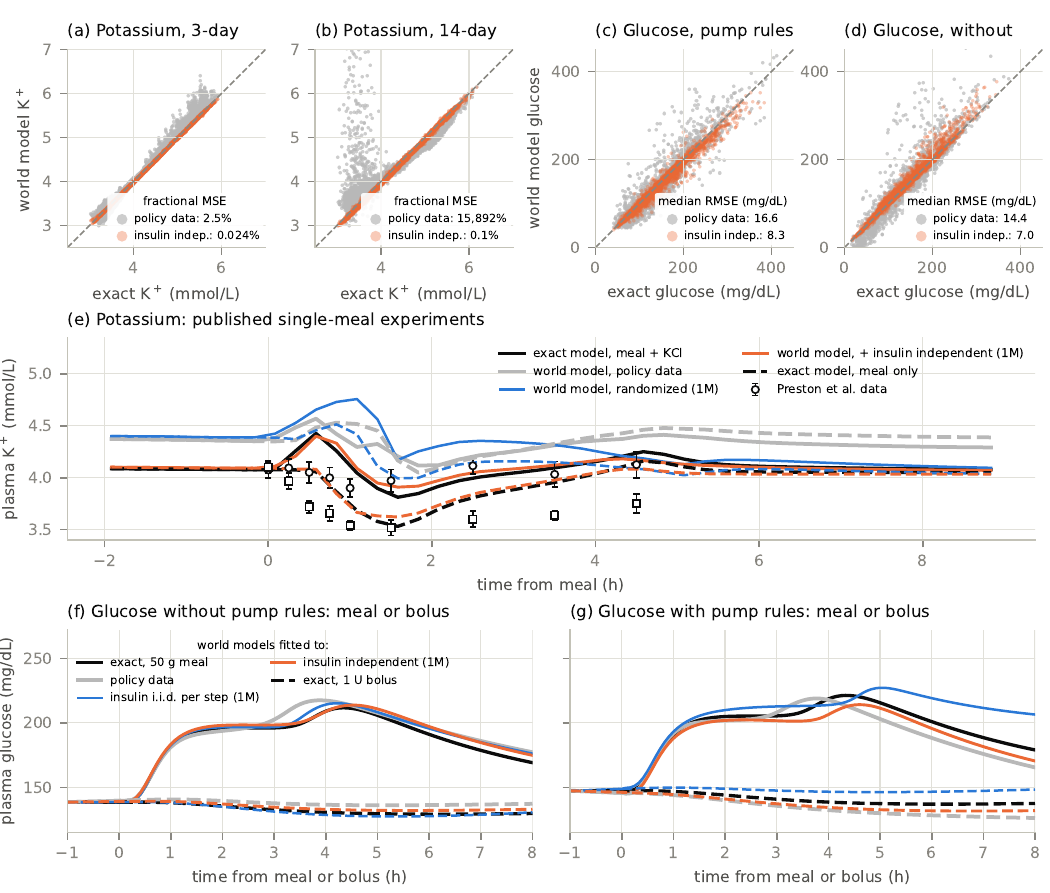}
\caption{What data the world model needs.
\changed{(a--d)~Predicted against exact plasma potassium or glucose over whole episodes, for world models trained on policy data (gray) and the surrogate world model (orange); error in the legend.
(e)~The published single-meal experiments with the human data of \citet{preston2015kaliuretic} (open markers); world models trained on policy data (gray) or with insulin tied to meals (blue) start from the wrong level.}
\added{(f,~g)~A 50~g meal (solid) or 1~U of insulin (dashed) given alone to a fasting virtual adult; blue: world model fitted to insulin drawn at random at every step.}}
\label{fig:surr}
\end{figure}

Two features of the designed data make the surrogate world model general (Fig.~\ref{fig:surr}).
First, random patients, intakes and doses cover the states that a policy never visits: with 1M transitions, against 8.3M of policy data, they correct the errors on held-out patients and on the multi-day experiments.
Second, varying insulin independently of meals, in a fifth of the episodes, allows the surrogate world model to reproduce the published single-meal experiments, in which a meal or a potassium chloride drink is given to a person at rest~\citep{preston2015kaliuretic}.
Without this variation, insulin rises only together with meals in the training data; the world model then learns that rising insulin means potassium is arriving, and it misses these experiments by 0.20 to 0.28~mmol/L.
\added{The diabetes simulator needed designed data even for world-model training, which failed when it started from the untrained policy's data.
As a surrogate, however, the diabetes world model depended less on the data design than the potassium model did (Fig.~\ref{fig:surr}c,~d,~f,~g).
With pump rules, random insulin at every step was nearly as accurate as designed data on the training adults, and policy data were at most three times worse.}

\begin{table}[!ht]
\centering\small
\caption{How closely each world model, run on its own, reproduces the mechanistic model. Entries are the root mean square error of plasma potassium against the exact model (mmol/L; mean $\pm$ SD over 3 seeds; lower is better; best per row in bold).
The last column is the surrogate recipe; each column to its left removes one part of it.
``Diverges'' denotes an error above 1~mmol/L.
Held-out patients and the multi-day experiments use the 14-day world models; the single-meal experiments use the 3-day world models.
A secretion dose below the trained range is a multiplier of 0.35 (trained range 0.5 to 2).}
\label{tab:surr}
\input{table_main.tex}
\end{table}

Table~\ref{tab:surr} ablates the surrogate's data recipe by removing one part at a time.
The world model trained on policy data was accurate enough to train the policy.
As a surrogate, however, it diverged for untreated patients and for most published experiments, because it had seen almost only well-treated patients.
Randomized data resolved the errors on held-out patients and the multi-day experiments with eight times less data (1M against 8.3M transitions).
\changed{Smaller randomized data sets were already useful: with 100K transitions, the 3-day world model had an error of 0.014~mmol/L, eight times lower than with the policy data (Table~\ref{tab:surr-full}).}

The published single-meal experiments exposed a subtler gap.
\changed{World models trained on randomized data still missed these experiments by 0.20 to 0.28~mmol/L, even before the meal (Fig.~\ref{fig:surr}e).}
The protocol starts from the published steady state, which holds insulin at a constant intermediate level.
In the randomized data, raised insulin had occurred only after a meal, while potassium from that meal was entering the blood, and the world models had learned this association.
Varying insulin independently in a fifth of the episodes removed it (last column).
The 3-day world model then reproduced the three single-meal experiments to within 0.023 to 0.033~mmol/L of the exact model.
It also fitted the human data about as well as the mechanistic model did:
The normalized errors were 0.064 against 0.066 for the meal, 0.046 against 0.046 for the meal with KCl, and 0.040 against 0.032 for KCl alone.
The same change improved the 14-day world model on every test, from 0.033 to 0.023~mmol/L on typical untreated patients, and from divergence to 0.041~mmol/L with a secretion dose below the trained range.

\changed{A world model that is used only to train a dosing policy may require less design, depending on the model.
We tested a naive recipe, which gives each training patient its usual meals and draws every dose at random over its full range at every control step.
On the potassium model, this recipe yielded policies as good as those from the designed recipe.
On the type 1 diabetes simulator with pump rules, in contrast, the same recipe lowered the treatment score by 0.037.
Thus, designed data are essential for a surrogate, whereas for a dosing policy their value depends on the model.}

\FloatBarrier
\Needspace{18\baselineskip}
\subsection{Surrogate Training Variants}
\label{app:build}
Table~\ref{tab:build} lists every change to the data or training of the surrogate world model that we tested (1M transitions, 14-day task).
\moved{The doses must likewise span a wider range than the policy will use: training on secretion doses from 0.25 to 4 times normal, instead of 0.5 to 2, reduced the error at 2.8 times normal from 0.15 to 0.03~mmol/L without material loss of accuracy elsewhere.}

\begin{table}[!ht]
\centering\small
\caption{Plasma-potassium RMSE (mmol/L) of 14-day world models over whole episodes on 256 held-out patients, as mean single seed/ensemble of 3.
Secretion doses are constant multipliers; the surrogate was trained on 0.5 to 2.
Best per column in bold.}
\label{tab:build}
\resizebox{\linewidth}{!}{%
\begin{tabular}{lcccccc}
\toprule
World model & untreated & random doses & secretion 0.35$\times$ & secretion 2.8$\times$ & secretion 6$\times$ & low filtration \\
\midrule
Surrogate (reference) & 0.023 / \textbf{0.009} & 0.020 / \textbf{0.010} & 0.041 / 0.015 & 0.152 / 0.101 & 3.1 / 3.3 & 0.023 / 0.011 \\
Wider doses (0.25--4$\times$) & 0.019 / 0.012 & 0.024 / 0.012 & 0.026 / \textbf{0.012} & \textbf{0.032} / \textbf{0.021} & 0.56 / 0.35 & 0.017 / 0.011 \\
Half policy data, half randomized & 0.021 / 0.010 & 0.020 / \textbf{0.010} & 0.048 / 0.023 & 0.080 / 0.064 & 0.83 / 0.77 & 0.019 / 0.010 \\
Half chosen by ensemble disagreement & 0.017 / 0.012 & \textbf{0.017} / 0.012 & 0.043 / 0.020 & 0.98 / 0.98 & 3.6 / 4.4 & 0.015 / 0.011 \\
32-step training loss & \textbf{0.014} / 0.010 & 0.018 / 0.011 & 0.027 / 0.016 & 0.096 / 0.092 & 0.59 / 0.58 & \textbf{0.014} / \textbf{0.009} \\
Noise injected into training states & 0.030 / 0.022 & 0.027 / 0.018 & 0.048 / 0.028 & 0.081 / 0.070 & \textbf{0.35} / \textbf{0.32} & 0.029 / 0.020 \\
Trained on filtration 0.8--1.3$\times$ only & 0.040 / 0.011 & 0.044 / \textbf{0.010} & 0.083 / 0.046 & 0.265 / 0.126 & 4.0 / 3.8 & 0.133 / 0.063 \\
\bottomrule
\end{tabular}}
\end{table}

\FloatBarrier
\Needspace{18\baselineskip}
\subsection{All Data Variants}
\label{app:variants}
Tables~\ref{tab:surr-full} and~\ref{tab:prot-full} list every data variant behind Section~\ref{sec:res-data}.
``Randomized'' data have no continuous-intake days.
``Randomized + continuous intake'' adds them, with insulin still tied to meals (the ``randomized data'' column of Table~\ref{tab:surr}).
The last variant also varies insulin independently.

\begin{table}[!ht]
\centering\small
\caption{All data variants. Plasma-potassium RMSE ($\downarrow$; mmol/L; mean $\pm$ SD over 3 seeds) of world models rolled out alone over whole untreated episodes on 256 held-out patients; best value per column in bold. ``Diverges'' means an error above 1~mmol/L.
Low filtration: patients below the training range.
Dose below range: a secretion multiplier of 0.35, below the training range of 0.5 to 2.}
\label{tab:surr-full}
{\footnotesize\setlength{\tabcolsep}{3pt}\input{table_surrogate.tex}}
\end{table}

\begin{table}[!ht]
\centering\small
\caption{Published experiments of \citet{stadt2022potassium} rerun through world models alone: plasma-potassium RMSE against the exact model ($\downarrow$; mmol/L; mean $\pm$ SD over 3 seeds); best value per row in bold.
Multi-day experiments use the 14-day world models, single-meal experiments the 3-day ones; randomized-data world models used 1M transitions.}
\label{tab:prot-full}
\resizebox{\linewidth}{!}{\input{table_protocols.tex}}
\end{table}

\FloatBarrier
\Needspace{18\baselineskip}
\section{Applications of the Surrogate World Model}
\label{app:uses}

\subsection{Surrogate-Only Training}
\label{app:offline}
\changed{World-model training on the potassium model refits its world model to new simulations throughout training and uses 8.3M exact-model transitions per task.
This number follows from a training schedule fixed in advance (2{,}000 iterations of 4 transitions for each of 1{,}024 patients) and was not minimized; it is therefore an upper bound on the simulations that world-model training requires.}
This appendix asks how many simulations the policy requires in practice, by training it in the surrogate world model alone.
The surrogate world model is fitted once to the 1M designed transitions and then held fixed.
The policy also collects its experience inside the surrogate world model, so policy training requires no further simulation.
\moved{Each episode starts from a training patient's steady state; the world model predicts each next state from the current state and the doses (Eq.~\eqref{eq:wm}), and the reward (Eq.~\eqref{eq:reward}) is computed from the predicted state.}

\begin{table}[!ht]
\centering\small
\caption{Policies trained with the surrogate world model (mean $\pm$ standard error over 3 seeds, 512 held-out patients), against the main-text methods.
Transitions count every exact-model simulation, including the 1M used to fit the surrogate.
Wall clock excludes about 1.5~min to simulate and fit the surrogate.}
\label{tab:offline}
\resizebox{\linewidth}{!}{%
\begin{tabular}{lccccc}
\toprule
Training method & 3-day score & 3-day wall clock & 14-day score & 14-day wall clock & transitions \\
\midrule
Surrogate-only training & $\mathbf{0.4861 \pm 0.0005}$ & 3.3 min & $0.7348 \pm 0.0002$ & 3.8 min & \textbf{1{,}000{,}272} \\
World-model training, starting from the surrogate & $0.4831 \pm 0.0001$ & 4.6 min & $0.7376 \pm 0.0001$ & 5.4 min & 9{,}257{,}808 \\
World-model training (main text) & $0.4815 \pm 0.0005$ & 9.5 min & $0.7375 \pm 0.0000$ & 12.2 min & 8{,}257{,}536 \\
Exact-model training & $0.4851 \pm 0.0020$ & 17.2 min & $\mathbf{0.7378 \pm 0.0001}$ & 32.4 min & 73{,}793{,}536 \\
\bottomrule
\end{tabular}}
\end{table}

Surrogate-only training scored 0.4861 on the 3-day task, the highest of any method, and 0.7348 on the 14-day task, 0.4\% below the best and above PPO (Table~\ref{tab:offline}).
The policy therefore requires far fewer simulations than the 8.3M used in the main text, provided that the data cover the states a good policy visits.
Two caveats apply.
\changed{First, the data recipe was found by trial and error. Insulin was varied independently of meals only after two earlier designs had failed, and the world models fitted to those designs required 13.3M additional simulations (6.6M per task).}
\added{The recipe emerged in three versions: randomized data, then added days with a continuous intake, then insulin varied independently of meals (Appendix~\ref{sec:res-data}).
Counting every world model fitted to the two earlier versions (both tasks, 10K to 1M transitions, three seeds each), the search for the recipe used 13.3M simulations, or 6.6M per task.
The shortest path to the final recipe, one 1M fit of each earlier version, adds 2M simulations per task to the 1M reported here.
The later variants of Appendix~\ref{app:build} used a further 27M simulations but came after the recipe had been fixed.}
Second, generating 1M transitions is cheap here; for a slow simulator, designing the data would carry most of the cost.

\begin{table}[!ht]
\centering\small
\caption{\added{Surrogate-only training on world models fitted to 1M transitions of each data recipe (mean $\pm$ standard error over 3 seeds, 512 held-out patients).
Left safe range: share of patients whose plasma potassium left 3 to 6~mmol/L.
The naive recipe gives each training patient its usual meals and draws both doses at random at every control step.}}
\label{tab:recipes}
\resizebox{\linewidth}{!}{%
\begin{tabular}{lcccc}
\toprule
& \multicolumn{2}{c}{3-day task} & \multicolumn{2}{c}{14-day task} \\
\cmidrule(lr){2-3}\cmidrule(lr){4-5}
Data recipe & score $\uparrow$ & left safe range $\downarrow$ & score $\uparrow$ & left safe range $\downarrow$ \\
\midrule
Randomized (first version) & $0.4800 \pm 0.0029$ & 0.6\% & $0.7112 \pm 0.0119$ & 0.6\% \\
\quad + continuous intake (second version) & $0.4790 \pm 0.0006$ & 0.2\% & $0.7320 \pm 0.0006$ & 0.4\% \\
\quad + insulin varied independently (final recipe) & $0.4861 \pm 0.0006$ & 0.3\% & $0.7348 \pm 0.0002$ & 0.4\% \\
Naive: usual meals, random doses at every step & $\mathbf{0.4881 \pm 0.0038}$ & 1.2\% & $\mathbf{0.7377 \pm 0.0001}$ & 0.4\% \\
\bottomrule
\end{tabular}}
\end{table}

\added{To test whether the dosing result depended on this search, we trained surrogate-only policies on world models fitted to 1M transitions of each version of the recipe, and by a naive recipe that requires no search (Table~\ref{tab:recipes}).
The naive recipe gives each training patient its usual meals and draws both doses at random at every control step.
Its policies scored 0.4\% above those of the final recipe on both tasks and were level with exact-model training on the 14-day task.
On the 3-day task, however, they allowed 1.2\% of patients to leave the safe range, against 0.3\% for the final recipe.
The two earlier versions scored 0.4 to 3.2\% below the final recipe. 
Spreading daily intake over 10 to 450~mEq while insulin remained tied to meals made the world model less accurate in the states where the policy acts, and varying insulin independently restored the score.
As a surrogate, however, the naive world model failed the published experiments.
Run on its own, it missed the 14-day loading experiment by 1.1~mmol/L, the 50-day depletion experiment by 0.21~mmol/L and the single-meal experiments by 0.20 to 0.60~mmol/L, against 0.015, 0.023 and 0.023 to 0.033~mmol/L for the final recipe.
On untreated 14-day episodes of the task's own patients, it was as accurate as the final recipe (0.022 against 0.023~mmol/L).
The search for the recipe was therefore the price of a surrogate that reproduces the published experiments, not of the dosing result: for a dosing policy alone, data concentrated on the task's own patients and meals were sufficient.
This did not hold on the type 1 diabetes simulator with pump rules, where a naive recipe with insulin drawn at random at every step lowered the treatment score by 0.037 (Appendix~\ref{app:sg}).}
Starting world-model training from the surrogate did not reach PPO's score sooner than starting from scratch, because fitting the surrogate spends 1M transitions up front; it finished level with exact-model training.

\FloatBarrier
\Needspace{18\baselineskip}
\subsection{Parameter Inference and Patient-Specific Dosing}
\label{app:psd}
\moved{For 256 held-out virtual patients, we simulated three days of hourly plasma potassium and daily urinary potassium with the exact model, added measurement noise, and treated the results as the patients' data.
We then estimated each patient's six parameters by gradient descent: starting from an initial guess, a model predicts the same measurements, and the parameters are updated to reduce the mismatch with the data.
We did this once with the exact model and once with an ensemble of three surrogate world models making the predictions; both start each prediction from the candidate patient's steady state, computed with the exact model.
For the type 1 diabetes simulator, the data were three days of glucose monitor readings every 5 minutes under the learned policy, without pump rules so that the exact model has a gradient to fit with.
All 27 parameters and the fasting glucose were estimated jointly.
Both recovered the gut signal and the intake well, and neither recovered aldosterone sensitivity.
These measurements cannot identify aldosterone sensitivity at all: even an ideal estimator would leave a standard deviation of 0.41 of its range.
What limits recovery is therefore the information in three days of potassium measurements, not the surrogate.
The ensemble did so 14 times faster and was clearly worse than the exact model only for one weakly identified parameter, the insulin transfer rate.}
\moved{Most individual parameters cannot be identified from three days of glucose readings, which carry no information at all on 9 of the 28 values.
Their estimates rest on the population distribution used as a prior.
Table~\ref{tab:inverse} therefore gives the diabetes bound with that prior, namely the uncertainty remaining as a share of the population's spread.
It is 0.07 to 0.12 for the clinical summaries and about 0.25 for the two best-recovered parameters.}
\moved{More surrogate data did not help: on 64 of these patients, world models trained on 100K or 3M transitions recovered parameters no better than the 1M model.}

We next asked whether the inferred parameters improve dosing.
We trained a policy with surrogate-only training that also receives the patient's six parameters, and tested it on the same 256 patients.
Given the true parameters, it scored 0.4\% below a policy trained the same way that sees only the readings; given the inferred parameters, it scored 0.6\% below.
The policy did use the parameters: given another patient's, it scored 6.8\% lower.
The readings-only policy adapts to each patient through feedback from the readings, so the parameters offer it no additional usable information.
The parameter-aware policy instead leans on how the surrogate world model represents the effect of the parameters on the dynamics, which carries the surrogate's errors, and on the inferred values, which carry inference errors; this is a likely reason it scored slightly lower rather than the same.
A dosing policy that sees the readings therefore needs no patient-specific parameters, and the 3.4\% gap to the optimizer that knows the patient more plausibly arises from that optimizer knowing the meals in advance.
\added{On the diabetes simulator, they did help: with the true parameters, the policy's treatment score rose by 0.047 to 0.049.
Insulin acts over one to two hours, and meals are unannounced, so feedback from the readings comes late.
With the inferred parameters, the score rose by 0.038, but the policy spent 2.35\% of the time below 70~mg/dL, against 0.43\%.
Errors in the inferred insulin sensitivity translate into overdoses.
Patient-specific dosing therefore helps only where feedback is slow, and it then needs better-identified parameters.}

\FloatBarrier
\Needspace{18\baselineskip}
\section{The Type 1 Diabetes Simulator}
\label{app:sg}
\paragraph{\added{Model and Pump Rules.}}
\added{The UVA/Padova 2008 simulator~\citep{Kovatchev_2009, Dalla_Man_2007} describes each virtual adult by 13 states (glucose in the stomach, gut, plasma and tissue, plasma insulin, liver and two subcutaneous depots, insulin action, and the subcutaneous glucose seen by the CGM) and 27 parameters.
We used the published simglucose code~\citep{xie2018simglucose}, including its parameter sets, its random meal generator (three main meals and snacks a day with random times and sizes), its random initial glucose and its CGM noise model.
Training patients are drawn from a log-normal distribution fitted to the parameters of 7 of the 10 virtual adults (\#001 to \#007), and the remaining 3 (\#008 to \#010) are held out for testing.
An episode lasts 3 days in 5-minute control steps (864 steps).
The policy observes the last 12 CGM readings and its own last 12 doses, and sets the insulin rate between 0 and 5 times the patient's basal rate; it observes neither meals nor parameters.
The version \emph{without pump rules} is the published model, which passes the insulin rate directly to the patient.
The version \emph{with pump rules} adds four rules of clinical practice: (i) each 5-minute dose is rounded to whole pulses of 0.05~U; (ii) insulin is suspended for 30 minutes when CGM falls below 70~mg/dL; (iii) 15~g of rescue carbohydrate is given when glucose falls below 70~mg/dL, at most once every 15 minutes; and (iv) the episode ends when glucose falls below 40 or rises above 450~mg/dL.
Termination enters every training objective as a smooth probability, as in the potassium tasks.}

\begin{figure}[!ht]
\centering
\includegraphics[width=\linewidth]{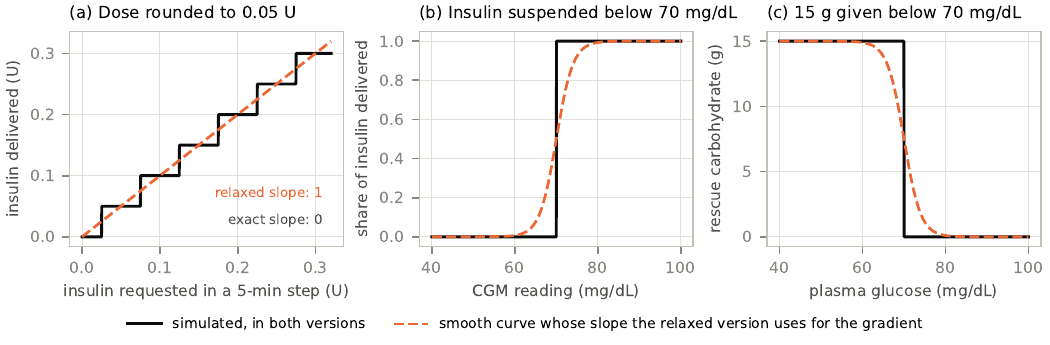}
\caption{\added{The pump rules of the type 1 diabetes simulator are step functions, so their exact derivative is zero.
Black: each rule as simulated. Orange: the smooth curve whose slope the relaxed simulator uses for derivatives only, with slope 1 for the rounding (a) and logistic curves of width 2~mg/dL for suspension (b) and rescue (c).}}
\label{fig:relax}
\end{figure}

\paragraph{\added{Hard and Relaxed Simulators.}}
\added{Recall that we refer to the diabetes simulator with pump rules as the \emph{hard simulator}.
Each pump rule is a step function: delivered insulin is the requested dose rounded to the nearest whole pulse, insulin delivery is either on or off, and rescue carbohydrate is either 0 or 15~g.
A step function has zero derivative almost everywhere, so the gradient of every later glucose value with respect to the dose is zero, and backpropagation through the hard simulator yields no learning signal (zero gradient).
As a baseline that still permits derivative-based training, we constructed a \emph{relaxed simulator}.
It produces the same forward trajectories as the hard simulator, so every state and score is identical;
only the derivative of each rule differs (Fig.~\ref{fig:relax}, orange), as in a straight-through estimator~\citep{bengio2013straightthrough}.
\changed{For rounding, it uses the derivative of the identity function (slope 1), so that a larger requested dose counts as more insulin delivered.}
For the suspension, it differentiates the logistic function $1-\sigma\big((70 - \mathrm{CGM})/2\big)$, which gives the share of insulin delivered.
Here $\sigma(x) = 1/(1+e^{-x})$, and CGM is in mg/dL.
For the rescue, it differentiates $15\,\sigma\big((70 - G)/2\big)$~g of carbohydrate, where $G$ is plasma glucose in mg/dL.
Because both simulators produce the same transitions, the data used to fit the world model are the same for either; only exact-model training uses the relaxed derivatives (Table~\ref{tab:which}).
Without pump rules, the simulator contains none of these step functions, and exact-model training backpropagates directly through the published model.
For speed, all training used our JAX implementation of the published equations, which agrees with the published code to within 0.09~mg/dL at every step of 150 three-day episodes (maximum absolute difference).}

\begin{table}[!ht]
\centering\small
\caption{\added{What each training method simulates and differentiates on the type 1 diabetes simulator with pump rules.
Every policy is scored on the hard simulator.
Without pump rules, all methods use the published model, and exact-model training uses its exact gradient.}}
\label{tab:which}
\begin{tabularx}{\linewidth}{>{\raggedright\arraybackslash}p{3.6cm}>{\raggedright\arraybackslash}X>{\raggedright\arraybackslash}X}
\toprule
Training method & Transitions simulated on & Gradient for the policy taken through \\
\midrule
World-model training & hard simulator, refitting the world model every iteration & world model fitted to hard-simulator transitions \\
Surrogate-only training & hard simulator, 1M designed transitions, once & surrogate world model fitted to them, held fixed \\
Exact-model training & hard simulator & relaxed simulator (smoothed derivatives) \\
\quad with the exact gradient & hard simulator & hard simulator (zero) \\
PPO, SAC & hard simulator & no dynamics: sampled doses and their scores \\
\bottomrule
\end{tabularx}
\end{table}

\paragraph{\added{Task and Training Objective.}}
\added{Each control step earns $r_k = -\mathrm{RI}(G_{k+1})/100 - 0.5\,\mathrm{softplus}\big((70 - G_{k+1})/5\big) - \mathbf{1}_{\text{rescue}}$, where $G$ is plasma glucose in mg/dL and $\mathrm{RI}$ is the risk index of \citet{Magni_2007}, which is zero at 112.5~mg/dL and rises steeply for low glucose.
Here $\mathbf{1}_{\text{rescue}}$ equals 1 in a step in which the pump rules deliver rescue carbohydrate and 0 otherwise, so that each rescue costs one unit of reward.
Ending the episode incurs a penalty of 10 plus, for every remaining step, the reward of glucose at the lower limit (40~mg/dL with pump rules; 10~mg/dL, the simglucose default, without them, where the upper limit is 600~mg/dL).
Policies are evaluated by time in range (70 to 180~mg/dL) and time below 70~mg/dL~\citep{Battelino_2019}, on 512 three-day episodes of the training adults with new meals and on the three held-out adults.
The policy and value networks, the horizon $H = 32$, and the PPO and SAC settings are those of the potassium tasks.}

\paragraph{\added{Training Data of the World Models.}}
\added{The surrogate data vary insulin independently of meals.
Each patient switches every 1 to 6 hours between seven insulin patterns:
a random constant rate, basal with noise, short bursts at the maximum rate, no insulin, independent random rates at every step, the maximum rate and a CGM-proportional rule.
The maximum rate drives glucose low, so that suspension and rescue occur.
Meals follow the published meal generator.
World-model training started from a world model fitted to 100K such transitions, which also remain in half of every world-model training batch.
Starting instead from the untrained policy's own transitions, as in the potassium tasks, failed.
The untrained policy delivers nearly constant basal insulin, so its data cannot separate the effect of insulin from that of the unannounced meals.
Within the first 200 iterations, the world model's 8-step error rose 9- to 45-fold, the policy exploited predicted lows that did not occur, and training ended at a treatment score of 0.74 on both versions (3 seeds).
The 100K designed transitions removed this failure in all 12 runs tested.
A naive recipe, with insulin drawn at random over its whole range at every step, trained surrogate-only policies whose treatment score was 0.037 lower with pump rules ($0.821 \pm 0.010$ against $0.858 \pm 0.013$, 3 seeds each).
Without pump rules, the scores were level ($0.814 \pm 0.032$ against $0.804 \pm 0.014$, with individual seeds ranging from 0.75 to 0.86).
Random insulin averages 2.5 times basal, so these data contain few long stretches of low insulin and high glucose.}

\paragraph{\added{Data Design and Accuracy.}}
\changed{Table~\ref{tab:sg-data} lists the error of world models fitted to each data recipe: the median, over 96 episodes of the training adults, of the glucose RMSE of three-day rollouts in which a proportional rule doses insulin (Fig.~\ref{fig:surr}c,~d).
This error measures long rollouts under a fixed rule, whereas policy training uses 32-step rollouts from the states that the policy visits and depends on the response to each dose.
World models fitted to policy data had errors of 26.5 and 14.0~mg/dL with and without pump rules, respectively.
With pump rules, the most accurate model was the world model of world-model training, at 7.7~mg/dL; it starts from 100K designed transitions and adds policy data.
With pump rules, the recipe that draws insulin at random at every step had an error close to that of the designed recipe (10.8 against 9.4~mg/dL), yet its policies scored 0.037 lower.
The median conceals the reason: 1 to 2\% of the rollouts of this world model diverged (glucose above 1{,}000~mg/dL), against none for the designed recipe, and it diverged for two of the seven adults given a meal or an insulin dose alone (Fig.~\ref{fig:surr}g).
These rare failures could explain the lower score, because they would mislead the policy for the affected patients.}

\changed{Without pump rules, the opposite occurred: random insulin had a 2.4-fold larger error (25.8 against 10.9~mg/dL), yet its policies scored comparably.
However, the designed recipe was not consistently more accurate, with seed medians ranging from 6.7 to 21.1~mg/dL, whereas the error of random insulin was moderate in every seed and may have remained small over the 32 steps of each imagined rollout, although we did not measure this; its comparable mean score also conceals a wider spread across seeds (0.75 to 0.86).
Given a meal or an insulin dose alone, without pump rules, the world model fitted to designed data followed the exact model to within 3.4 and 2.8~mg/dL, respectively, on average over the training adults, whereas policy data gave 7.9 and 4.2~mg/dL (Fig.~\ref{fig:surr}f).
On the held-out adults with pump rules, some three-day runs diverged with every recipe (Table~\ref{tab:sg-data}).
Whether the gradient through each world model accounts for these differences remains an open question.}

\begin{table}[!ht]
\centering\small
\caption{\added{Type 1 diabetes: error of world models run on their own for three days, for each training data recipe (median over 96 episodes of the glucose RMSE in mg/dL, training adults, insulin from a proportional rule on the glucose readings; mean and range over seeds).
Last column: seeds whose three-day runs on the held-out adults with pump rules ran away (glucose above 1{,}000~mg/dL) in more than 5\% of episodes.}}
\label{tab:sg-data}
\resizebox{\linewidth}{!}{%
\begin{tabular}{lcccc}
\toprule
Data recipe (seeds) & transitions & with pump rules & without pump rules & seeds with runaways \\
\midrule
Insulin varied independently (5) & 100K & 12.3 (10.3--15.3) & 10.8 (7.5--17.1) & 4 of 5 \\
Insulin varied independently (5) & 1M & 9.4 (6.0--12.7) & 10.9 (6.7--21.1) & 4 of 5 \\
Insulin at random every step (3) & 1M & 10.8 (9.8--11.8) & 25.8 (22.3--29.2) & 3 of 3 \\
Policy data (3) & 8.3M & 26.5 (16.6--43.0) & 14.0 (9.5--18.0) & 1 of 3 \\
100K designed + policy data (5) & 8.4M & 7.7 (6.6--9.4) & 9.8 (4.3--14.5) & 5 of 5 \\
\bottomrule
\end{tabular}}
\end{table}

\begin{table}[!ht]
\centering\small
\caption{\added{Type 1 diabetes simulator, all methods (training adults; mean $\pm$ standard error over 5 seeds, SAC and the world-model start from policy data 3, exact gradient 1).
Score: treatment score, the fraction of time in range (70 to 180~mg/dL); time below 70~mg/dL in percent of time; wall clock on one GPU shared by up to three runs.}}
\label{tab:sg-full}
\resizebox{\linewidth}{!}{%
\begin{tabular}{lcccccccc}
\toprule
& & \multicolumn{3}{c}{without pump rules} & \multicolumn{4}{c}{with pump rules} \\
\cmidrule(lr){3-5}\cmidrule(lr){6-9}
Training method & transitions & score & below 70 & wall clock & score & below 70 & rescues per day & wall clock \\
\midrule
World-model training & 8{,}361{,}586 & $0.838 \pm 0.010$ & 0.20 & 7.5 min & $0.835 \pm 0.009$ & 0.08 & 0.09 & 9.0 min \\
\quad starting from the untrained policy's data & 8{,}257{,}536 & $0.739 \pm 0.007$ & 0.17 & 8.2 min & $0.745 \pm 0.061$ & 0.10 & 0.11 & 8.4 min \\
Exact-model training (relaxed with pump rules) & 73{,}793{,}536 & $0.839 \pm 0.003$ & 0.16 & 18.9 min & $0.832 \pm 0.007$ & 0.06 & 0.07 & 17.5 min \\
\quad exact gradient (zero) & 73{,}793{,}536 & & & & 0.245 & 0.00 & 0 (35\% ended) & 9.0 min \\
Surrogate-only training & 1{,}000{,}448 & $0.817 \pm 0.011$ & 0.14 & 5.4 min & $0.857 \pm 0.007$ & 0.17 & 0.19 & 6.0 min \\
PPO in the surrogate world model & 1{,}000{,}448 & $0.817 \pm 0.014$ & 0.49 & 15.0 min & $0.848 \pm 0.006$ & 0.24 & 0.26 & 14.6 min \\
PPO & 98{,}304{,}000 & $0.831 \pm 0.007$ & 0.33 & 19.8 min & $0.812 \pm 0.015$ & 0.11 & 0.12 & 23.5 min \\
SAC & 16{,}384{,}000 & $0.803 \pm 0.035$ & 0.66 & 14.9 min & $0.742 \pm 0.072$ & 0.06 & 0.07 & 26.7 min \\
\bottomrule
\end{tabular}}
\end{table}

\paragraph{\added{Results.}}
\added{With pump rules, world-model training reached PPO's final score after 3.4M simulations, against 9.5M for exact-model training through the relaxed simulator.
Table~\ref{tab:sg-full} lists every method.
On the three held-out adults, the main methods scored 0.68 to 0.72, in the same order.
The 90\% confidence interval of world-model minus exact-model training was $[-0.022, +0.020]$ without pump rules and $[-0.018, +0.025]$ with them.
Both contain zero but are wider than in the potassium tasks, mainly because one seed of world-model training ended at 0.799 without pump rules.
The tuned PID rule of the main text (target 130~mg/dL, integral time 18~h, derivative time 4~h) reached 77.8 and 77.5\% time in range, and basal-bolus therapy 96.7 and 89.6\%; the learned policy was higher than the PID rule in 93 and 90\% of episodes.}
\added{The pump rules changed little for the methods that backpropagate, and they lowered the scores of PPO and SAC by 0.019 and 0.061, respectively.
Surrogate-only training scored 0.040 higher with them.}

\begin{figure}[!ht]
\centering
\includegraphics[width=\linewidth]{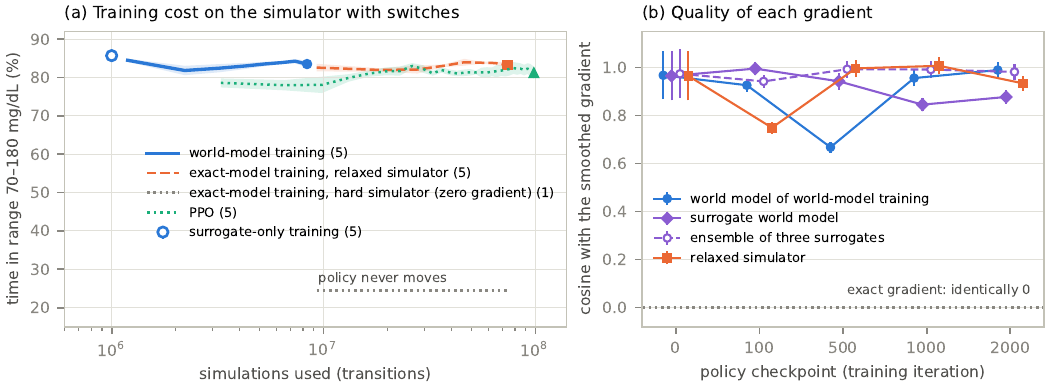}
\caption{\added{Type 1 diabetes simulator with pump rules: where the mechanistic model's gradient is zero, the world model supplies a useful one.
(a)~Time in range of the policy against the simulations used in training (mean $\pm$ standard error; seeds in brackets); the open circle is surrogate-only training, all of whose simulations were spent fitting the surrogate world model.
With the exact gradient, which is zero, the policy keeps its initial dosing.
(b)~Cosine between each method's gradient of the 32-step objective and the smoothed gradient, the gradient of the objective averaged over small random changes of the policy, estimated by finite differences through the hard simulator; five checkpoints of one world-model training run (1 means the same direction; $\pm$ standard error).}}
\label{fig:switch}
\end{figure}
\paragraph{\added{Quality of the World Model's Gradient.}}
\moved{Its gradient was close to one estimated by finite differences through the hard simulator, with cosines of 0.67 to 0.99 (Appendix~\ref{app:sg}).}
\added{To verify that the world model's gradient on the hard simulator is informative and not merely nonzero, we compared the gradient that each method computes for the 32-step objective (Eq.~\eqref{eq:shac}) with a reference, the \emph{smoothed gradient}.
The smoothed gradient is the gradient of the same objective averaged over small random perturbations of the policy's weights, and it remains informative where the exact derivative is zero.
We estimated the smoothed gradient by finite differences through the hard simulator, using 8{,}192 pairs of random perturbations, at five checkpoints of one world-model training run (details below).
The gradients of all three world models (the world model of world-model training, the surrogate world model and an ensemble of three surrogates) were closely aligned with the smoothed gradient, with cosines of 0.67 to 0.99 (Fig.~\ref{fig:switch}b).
The gradient of the relaxed simulator reached 0.75 to 1.0.
Without pump rules, the exact gradient agreed with the smoothed gradient at every checkpoint (0.97 to 1.03), which validates the estimate.
Estimated cosines can exceed 1 by sampling noise (Appendix~\ref{app:sg}).
On that version, the cosine of the surrogate world model's gradient fell to 0.36 at the last checkpoint, as the policy reached states outside the surrogate's training data, whereas the ensemble of three stayed at 0.94 or above.}

\paragraph{\added{Gradient Estimate.}}
\added{For Fig.~\ref{fig:switch}b and Table~\ref{tab:sg-cos}, the true objective $J$ is the discounted 32-step (or 128-step) reward from 256 states visited by the checkpoint policy in the simulator, with the hard rules and hard termination, and with the meals and CGM noise of those episodes held fixed.
The smoothed gradient $g = \nabla_\psi \mathbb{E}_\epsilon[J(\psi + \sigma\epsilon)]$, with $\sigma = 0.01$ and $\epsilon$ standard normal, is estimated from 8{,}192 antithetic pairs, $\hat g = \mathrm{mean}_i\, \epsilon_i\,[J(\psi + \sigma\epsilon_i) - J(\psi - \sigma\epsilon_i)]/(2\sigma)$.
The policy has 72{,}449 parameters, so the norm of $\hat g$ is dominated by sampling noise.
We therefore split the pairs into 8 groups and estimate $\|g\|^2$ without bias from products between groups.
A method's gradient $v$ is that of the same objective computed through its own dynamics, as in training. Its cosine with the smoothed gradient is then $(v \cdot \hat g)/(\|v\|\,\|g\|)$, with a jackknife standard error over the groups of 0.02 to 0.04 (0.07 to 0.10 at the untrained policy).
Because $\|g\|$ is estimated separately from $v \cdot \hat g$, the estimated cosine is not bounded by 1, and sampling noise can place it slightly above 1 when the true cosine is close to 1.
}

\begin{table}[!ht]
\centering\small
\caption{\added{Cosine between each method's gradient and the smoothed gradient, range over the five checkpoints of Fig.~\ref{fig:switch}b (arrows: checkpoints in order).
Estimated cosines can exceed 1 by sampling noise (Appendix~\ref{app:sg}).}}
\label{tab:sg-cos}
\resizebox{\linewidth}{!}{%
\begin{tabular}{lccccc}
\toprule
Model, horizon & exact model & relaxed simulator & world model of world-model training & surrogate world model & ensemble of three surrogates \\
\midrule
Without pump rules, 32 steps & 0.97--1.03 & & 0.87--1.03 & $1.02 \to 0.80 \to 0.64 \to 0.63 \to 0.36$ & 0.94--1.03 \\
With pump rules, 32 steps & 0 (exactly) & 0.75--1.01 & 0.67--0.99 & 0.85--1.00 & 0.94--0.99 \\
Without pump rules, 128 steps & 0.97--1.06 & & 0.87--1.06 & 0.86--1.06 & 0.92--1.06 \\
With pump rules, 128 steps & 0 (exactly) & 0.69--1.03 & 0.65--1.02 & $1.02 \to \dots \to 0.47$ & 0.45--1.02 \\
\bottomrule
\end{tabular}}
\end{table}

\paragraph{\added{The Published Code in the Training Loop.}}
\added{The published Python code of the diabetes simulator takes 27 to 38~ms per transition.
With that code generating its data, surrogate-only training took 1.2~h in total.
This is 98.6\% less than the estimated 86~h for PPO and 84\% less than the 7~h for world-model training (Table~\ref{tab:sg-time}).
Exact-model training cannot use that code at all, because it provides no derivatives.
Table~\ref{tab:sg-time} gives the measured cost of training with the published Python code, using 10 processes on a 6-core desktop processor.
Surrogate-only training was run end to end with the published code generating its 1M transitions, and the resulting policies were then scored in the JAX implementation.
For PPO, we ran the published code for its first 1M transitions, with the policy and its updates computed as in all other runs, to measure the rate at which it collects transitions; its full budget is extrapolated from this rate.}

\begin{table}[!ht]
\centering\small
\caption{\added{Training with the published simglucose code (Python, adaptive solver; 10 processes).
Full budgets other than surrogate-only training are extrapolated from the speed PPO measured while training on the published code, 318 transitions per second including policy and update time.}}
\label{tab:sg-time}
\begin{tabular}{lcc}
\toprule
Training method & transitions & time \\
\midrule
Surrogate-only training (measured end to end) & 1.0M & 1.2~h \\
\quad generating the data / fitting / policy training & & 1.06~h / 4~min / 7~min \\
World-model training & 8.4M & about 7~h \\
SAC & 16.4M & about 14~h \\
PPO, first 16 iterations (measured) & 1.05M & 55~min \\
PPO, full budget & 98.3M & about 86~h \\
Exact-model training & 73.8M & not possible (no derivatives) \\
\bottomrule
\end{tabular}
\end{table}

\paragraph{\added{Reuse and Ensembles.}}
\added{The four new goals with pump rules are reported in Section~\ref{sec:res-goals}; Table~\ref{tab:sg-reuse} gives all eight cases (four goals on two versions), together with the policy trained for the original goal and not retrained.}
\moved{The goals were glucose targets of 100 and 140~mg/dL, a four-fold heavier penalty on low glucose, and restriction to the third of patients with the highest insulin needs.
Each policy took 5 minutes, against 11 to 14 minutes and 73.8M simulations for exact-model training.
The gaps were larger than in the potassium tasks, because surrogate-only training already trails exact-model training on these patients.}
\moved{In six of the eight cases, surrogate-only training stayed as close to exact-model training as on the original task, or closer.
With a target of 100~mg/dL without pump rules, the policy exploited errors of the surrogate world model near low glucose and ended worse than the policy trained for the original goal ($-0.0817$ against $-0.0738$).}

\begin{table}[!ht]
\centering\small
\caption{\added{Type 1 diabetes: reusing one surrogate world model for four new goals, on both versions of the simulator.
Scores are the mean score per step of each goal's own task (negative risk index with penalties; 0 is best) on 512 episodes drawn for each goal.
Not retrained: the policy trained by surrogate-only training for the original goal, scored on the new goal.
Surrogate-only training and not retrained: mean $\pm$ standard error over 3 seeds; exact-model training: one seed. $^{\dagger}$Gradient through the relaxed simulator.}}
\label{tab:sg-reuse}
\resizebox{\linewidth}{!}{\input{table_reuse_sg.tex}}
\end{table}

\added{Training through an ensemble of three surrogate world models (3M simulations) reduced the spread across seeds with pump rules from $\pm 0.013$ to $\pm 0.002$ and raised the score on held-out adults by 0.011.
Penalizing disagreement between the ensemble members added at most 0.007 further, which is within seed noise.
Stopping imagined rollouts where the members disagree let one policy without pump rules spend 10\% of the time below 70~mg/dL.}
\FloatBarrier
\end{document}

%% file: fig_method.tex
\begin{tikzpicture}[
  font=\sffamily\small,
  stepbox/.style={draw=black!70, fill=stepyellow, rounded corners=2pt, minimum width=3.3cm, minimum height=1.05cm, align=center, font=\sffamily\small\bfseries},
  comp/.style={draw=#1!80!black, fill=#1!12, rounded corners=3pt, align=center, font=\sffamily\scriptsize, inner sep=3pt},
  pool/.style={draw=#1!80!black, fill=#1!25, ellipse, minimum width=1.25cm, minimum height=0.55cm, font=\sffamily\scriptsize, inner sep=1pt},
  flow/.style={-{Stealth[length=2.6mm]}, line width=1.1pt, color=flowteal},
  thin/.style={-{Stealth[length=1.8mm]}, line width=0.6pt, color=black!70},
  db/.style={cylinder, shape border rotate=90, aspect=0.22, draw=#1!80!black, fill=#1!18, minimum width=1.25cm, minimum height=0.95cm, align=center, font=\sffamily\scriptsize},
  nn/.style={circle, draw=#1!80!black, fill=#1!35, minimum size=0.21cm, inner sep=0pt},
]
\node[stepbox] (s1) at (0, 0)     {1. Start from a\\published model};
\node[stepbox] (s2) at (0, -2.55) {2. Run the model on\\virtual patients};
\node[stepbox] (s3) at (0, -5.1)  {3. Fit a neural\\world model};
\node[stepbox] (s4) at (0, -7.65) {4. Train the policy\\inside the world model};
\node[stepbox] (s5) at (0, -10.2) {5. Test the policy on\\the exact model};
\foreach \a/\b in {s1/s2, s2/s3, s3/s4, s4/s5} \draw[flow] (\a) -- (\b);

\node[comp=mechblue, minimum width=8.6cm, minimum height=2.4cm] (mech) at (6.55, -0.15) {};
\node[font=\sffamily\scriptsize\bfseries, anchor=north west, text=mechblue!80!black] at ([xshift=2pt,yshift=-2pt]mech.north west) {Published potassium model (Stadt et al.\ 2022)};
\node[comp=mechblue] (gut) at (2.95, -0.3) {gut};
\node[comp=mechblue] (pla) at (4.55, -0.3) {plasma};
\node[comp=mechblue] (int) at (6.3, -0.3) {interstitial\\fluid};
\node[comp=mechblue] (mus) at (8.2, -0.3) {muscle\\cells};
\node[comp=mechblue] (kid) at (4.55, -1.05) {kidney};
\node[comp=mechblue, font=\sffamily\tiny] (hor) at (9.9, -0.3) {insulin,\\aldosterone};
\draw[thin] (gut) -- (pla);
\draw[thin, <->] (pla) -- (int);
\draw[thin, <->] (int) -- (mus);
\draw[thin] (pla) -- (kid);
\draw[thin, dashed] (hor) -- (mus);
\node[font=\sffamily\tiny, anchor=west, text=black!75, align=left] at (6.25, -1.05) {needs only: step forward from a given state,\\with doses and inputs (Table~\ref{tab:methods})};

\node[pool=mechblue] (p1) at (2.8, -2.25) {patient};
\node[pool=wmorange] (p2) at (3.25, -2.75) {patient};
\node[pool=poaqua]  (p3) at (2.75, -3.2) {patient};
\node[font=\sffamily\tiny, align=center, text=black!75] at (3.15, -3.75) {kidney function, hormone\\sensitivity, diet differ};
\node[comp=mechblue, minimum width=2.1cm, minimum height=1.0cm] (sim) at (6.05, -2.7) {exact model\\(meals, doses)};
\node[db=wmorange] (data) at (9.4, -2.7) {transitions\\(state, dose,\\next state)};
\draw[thin] (3.95, -2.7) -- (sim);
\draw[thin] (sim) -- (data);

\node[comp=wmorange, minimum width=8.6cm, minimum height=1.85cm] (wmbox) at (6.55, -5.1) {};
\node[font=\sffamily\scriptsize\bfseries, anchor=north west, text=wmorange!80!black] at ([xshift=2pt,yshift=-2pt]wmbox.north west) {Neural world model: predicts the next body state};
\foreach \i in {0,...,3} \node[nn=wmorange] (a\i) at (4.6, -4.75 - 0.32*\i) {};
\foreach \i in {0,...,4} \node[nn=wmorange] (b\i) at (5.5, -4.6 - 0.32*\i) {};
\foreach \i in {0,...,4} \node[nn=wmorange] (c\i) at (6.4, -4.6 - 0.32*\i) {};
\foreach \i in {0,...,2} \node[nn=wmorange] (d\i) at (7.3, -4.9 - 0.32*\i) {};
\foreach \i in {0,...,3} \foreach \j in {0,...,4} \draw[black!25, line width=0.25pt] (a\i) -- (b\j);
\foreach \i in {0,...,4} \foreach \j in {0,...,4} \draw[black!25, line width=0.25pt] (b\i) -- (c\j);
\foreach \i in {0,...,4} \foreach \j in {0,...,2} \draw[black!25, line width=0.25pt] (c\i) -- (d\j);
\node[font=\sffamily\tiny, align=right, anchor=east] at (4.4, -5.2) {state now,\\dose, meals,\\patient};
\node[font=\sffamily\tiny, align=left, anchor=west] at (7.5, -5.2) {state in\\15 min or 1 h};
\node[font=\sffamily\tiny, align=left, anchor=west, text=black!75] at (8.75, -5.2) {trained on its own\\8-step predictions};

\node[comp=poaqua, minimum width=1.55cm, minimum height=0.8cm] (pol) at (3.3, -7.65) {policy\\network};
\node[comp=wmorange, minimum width=1.55cm, minimum height=0.8cm] (w1) at (5.45, -7.65) {world\\model};
\node[comp=wmorange, minimum width=1.55cm, minimum height=0.8cm] (w2) at (7.35, -7.65) {world\\model};
\node[font=\sffamily\small] (dots) at (8.75, -7.65) {$\cdots$};
\node[comp=mechblue, minimum width=1.2cm, minimum height=0.8cm, font=\sffamily\tiny] (rew) at (10.0, -7.65) {exact\\reward};
\draw[thin] (pol) -- node[above, font=\sffamily\tiny] {dose} (w1);
\draw[thin] (w1) -- (w2);
\draw[thin] (w2) -- (dots);
\draw[thin] (dots) -- (rew);
\draw[-{Stealth[length=1.8mm]}, line width=0.8pt, color=poaqua!80!black, dashed] (rew.south) to[bend left=22] node[below, font=\sffamily\tiny, text=poaqua!70!black] {gradient of the summed reward, back through 32 imagined steps} (pol.south);

\node[comp=poaqua, minimum width=1.55cm, minimum height=0.8cm] (pol2) at (3.3, -10.2) {policy\\network};
\node[comp=mechblue, minimum width=2.1cm, minimum height=0.8cm] (sim2) at (6.05, -10.2) {exact model};
\node[font=\sffamily\tiny, align=left, anchor=west, text=black!75] at (7.4, -10.2) {512 held-out virtual patients;\\plasma K$^+$ kept near 4.2 mmol/L};
\draw[thin, <->] (pol2) -- node[above=1.5pt, font=\sffamily\tiny, fill=white, inner sep=1pt] {doses, readings} (sim2);

\draw[flow, rounded corners=6pt] (s4.west) -- ++(-0.55, 0) |- node[pos=0.25, left, font=\sffamily\tiny, text=flowteal, align=right] {current policy\\collects new data} (s2.west);
\end{tikzpicture}

%% file: table_reuse.tex
\footnotesize
\begin{minipage}[t]{0.485\linewidth}
\centering
\begin{tabular*}{\linewidth}[t]{@{\extracolsep{\fill}}lcc}
\toprule
\multicolumn{3}{l}{\textbf{Potassium homeostasis} (14-day task)} \\
& \multicolumn{2}{c}{treatment score $\uparrow$} \\
\cmidrule(lr){2-3}
New goal & surrogate-only & exact-model \\
\midrule
Target 4.0~mmol/L & $0.6975 \pm 0.0002$ & 0.7001 \\
Target 4.5~mmol/L & $0.7501 \pm 0.0002$ & 0.7530 \\
Dose cost $c = 0.10$ & $0.6729 \pm 0.0002$ & 0.6754 \\
Filtration 0.5--0.8$\times$ only & $0.7226 \pm 0.0004$ & 0.7252 \\
\bottomrule
\end{tabular*}
\end{minipage}\hfill
\begin{minipage}[t]{0.485\linewidth}
\centering
\begin{tabular*}{\linewidth}[t]{@{\extracolsep{\fill}}lcc}
\toprule
\multicolumn{3}{l}{\textbf{Type 1 diabetes} (with pump rules)} \\
& \multicolumn{2}{c}{task score $\uparrow$} \\
\cmidrule(lr){2-3}
New goal & surrogate-only & exact-model$^{\dagger}$ \\
\midrule
Target 100~mg/dL & $-0.0702 \pm 0.0014$ & $-0.0632$ \\
Target 140~mg/dL & $-0.0280 \pm 0.0009$ & $-0.0247$ \\
Low-glucose penalty $\times 4$ & $-0.0591 \pm 0.0044$ & $-0.0672$ \\
Highest-insulin third & $-0.0435 \pm 0.0019$ & $-0.0540$ \\
\bottomrule
\end{tabular*}
\end{minipage}

%% file: table_speed.tex
\begin{tabular}{lcccccc}
\toprule
& \multicolumn{3}{c}{3-day task (15-minute steps)} & \multicolumn{3}{c}{14-day task (hourly steps)} \\
\cmidrule(lr){2-4}\cmidrule(lr){5-7}
Time for & exact & world model & speed-up & exact & world model & speed-up \\
\midrule
One transition, one patient & 1.11 ms & 0.0333 ms & \textbf{33$\times$} & 2.09 ms & 0.0512 ms & \textbf{41$\times$} \\
One transition per patient, 1{,}024 at once & 1.72 $\mu$s & 0.101 $\mu$s & \textbf{17$\times$} & 3.38 $\mu$s & 0.106 $\mu$s & \textbf{32$\times$} \\
Whole episode, 512 patients & 0.517 s & 0.0193 s & \textbf{27$\times$} & 1.2 s & 0.024 s & \textbf{50$\times$} \\
\bottomrule
\end{tabular}

%% file: table_main.tex
\begin{tabular}{lccc}
\toprule
& \multicolumn{3}{c}{World model trained on} \\
\cmidrule(lr){2-4}
Test & policy data & randomized data & \makecell{randomized data,\\insulin varied independently} \\
& (8.3M transitions) & (1M) & (1M) \\
\midrule
\multicolumn{4}{l}{\textit{Held-out virtual patients, untreated for 14 days}} \\
\quad typical patients & diverges & 0.033 $\pm$ 0.012 & $\mathbf{0.023\pm0.002}$ \\
\quad low kidney filtration & diverges & 0.033 $\pm$ 0.013 & $\mathbf{0.023\pm0.005}$ \\
\quad secretion dose below the trained range & diverges & diverges & $\mathbf{0.041\pm0.013}$ \\
\addlinespace
\multicolumn{4}{l}{\textit{Published experiments of \citet{stadt2022potassium}}} \\
\quad 10 days of normal meals & 0.023 $\pm$ 0.007 & 0.017 $\pm$ 0.003 & $\mathbf{0.012\pm0.003}$ \\
\quad potassium loading, 400 mEq/day for 4 days & diverges & 0.038 $\pm$ 0.010 & $\mathbf{0.015\pm0.004}$ \\
\quad potassium depletion, 25 mEq/day for 30 days & 0.635 $\pm$ 0.042 & 0.032 $\pm$ 0.014 & $\mathbf{0.023\pm0.012}$ \\
\quad single meal with KCl & 0.230 $\pm$ 0.017 & 0.256 $\pm$ 0.028 & $\mathbf{0.033\pm0.009}$ \\
\quad single potassium-free meal & 0.273 $\pm$ 0.110 & 0.281 $\pm$ 0.030 & $\mathbf{0.030\pm0.006}$ \\
\quad KCl without a meal & 0.201 $\pm$ 0.111 & 0.201 $\pm$ 0.105 & $\mathbf{0.023\pm0.003}$ \\
\bottomrule
\end{tabular}

%% file: table_surrogate.tex
\begin{tabular}{llcccccc}
\toprule
& & \multicolumn{3}{c}{3-day world model} & \multicolumn{3}{c}{14-day world model} \\
\cmidrule(lr){3-5}\cmidrule(lr){6-8}
Training data & Size & like training & low filtration & dose below range & like training & low filtration & dose below range \\
\midrule
Policy data & 8.3M & 0.115 $\pm$ 0.006 & 0.105 $\pm$ 0.009 & 0.190 $\pm$ 0.019 & diverges & diverges & diverges \\
Randomized & 10K & diverges & diverges & diverges & 0.258 $\pm$ 0.060 & 0.319 $\pm$ 0.054 & 0.962 $\pm$ 0.775 \\
Randomized & 100K & 0.014 $\pm$ 0.001 & 0.014 $\pm$ 0.001 & 0.031 $\pm$ 0.007 & 0.199 $\pm$ 0.126 & 0.051 $\pm$ 0.010 & diverges \\
Randomized & 1M & $\mathbf{0.010\pm0.004}$ & $\mathbf{0.010\pm0.004}$ & 0.017 $\pm$ 0.003 & 0.035 $\pm$ 0.012 & 0.031 $\pm$ 0.009 & 0.421 $\pm$ 0.352 \\
Randomized + continuous intake & 100K & 0.015 $\pm$ 0.003 & 0.019 $\pm$ 0.002 & 0.028 $\pm$ 0.004 & 0.136 $\pm$ 0.069 & 0.095 $\pm$ 0.032 & diverges \\
Randomized + continuous intake & 1M & 0.011 $\pm$ 0.004 & $\mathbf{0.010\pm0.003}$ & 0.019 $\pm$ 0.003 & 0.033 $\pm$ 0.012 & 0.033 $\pm$ 0.013 & diverges \\
\quad + insulin varied independently & 1M & 0.011 $\pm$ 0.002 & 0.012 $\pm$ 0.003 & $\mathbf{0.016\pm0.002}$ & $\mathbf{0.023\pm0.002}$ & $\mathbf{0.023\pm0.005}$ & $\mathbf{0.041\pm0.013}$ \\
\bottomrule
\end{tabular}

%% file: table_protocols.tex
\begin{tabular}{lcccc}
\toprule
Published experiment (Stadt et al.) & Policy data & Randomized & + continuous intake & + insulin independent \\
& 8.3M & 1M & 1M & 1M \\
\midrule
10 days, normal meals & 0.023 $\pm$ 0.007 & 0.019 $\pm$ 0.013 & 0.017 $\pm$ 0.003 & $\mathbf{0.012\pm0.003}$ \\
14 days, 400 mEq/day on days 3 to 6 & diverges & 0.032 $\pm$ 0.027 & 0.038 $\pm$ 0.010 & $\mathbf{0.015\pm0.004}$ \\
50 days, 25 mEq/day on days 6 to 35 & 0.635 $\pm$ 0.042 & 0.037 $\pm$ 0.014 & 0.032 $\pm$ 0.014 & $\mathbf{0.023\pm0.012}$ \\
single meal with 35 mEq KCl (Preston protocol) & 0.230 $\pm$ 0.017 & 0.214 $\pm$ 0.051 & 0.256 $\pm$ 0.028 & $\mathbf{0.033\pm0.009}$ \\
single potassium-free meal (Preston protocol) & 0.273 $\pm$ 0.110 & 0.224 $\pm$ 0.046 & 0.281 $\pm$ 0.030 & $\mathbf{0.030\pm0.006}$ \\
35 mEq KCl only (Preston protocol) & 0.201 $\pm$ 0.111 & 0.170 $\pm$ 0.043 & 0.201 $\pm$ 0.105 & $\mathbf{0.023\pm0.003}$ \\
\bottomrule
\end{tabular}

%% file: table_reuse_sg.tex
\begin{tabular}{lcccccc}
\toprule
& \multicolumn{3}{c}{without pump rules} & \multicolumn{3}{c}{with pump rules} \\
\cmidrule(lr){2-4}\cmidrule(lr){5-7}
Goal & surrogate-only & exact-model & not retrained & surrogate-only & exact-model$^{\dagger}$ & not retrained \\
\midrule
Original goal & $-0.0508$ & $-0.0456$ & & $-0.0522$ & $-0.0439$ & \\
\midrule
Target 100~mg/dL & $-0.0817 \pm 0.0016$ & $-0.0654$ & $-0.0738 \pm 0.0027$ & $-0.0702 \pm 0.0014$ & $-0.0632$ & $-0.0698 \pm 0.0024$ \\
Target 140~mg/dL & $-0.0305 \pm 0.0009$ & $-0.0250$ & $-0.0340 \pm 0.0006$ & $-0.0280 \pm 0.0009$ & $-0.0247$ & $-0.0451 \pm 0.0067$ \\
Low-glucose penalty $\times 4$ & $-0.0692 \pm 0.0036$ & $-0.0607$ & $-0.0721 \pm 0.0024$ & $-0.0591 \pm 0.0044$ & $-0.0672$ & $-0.0913 \pm 0.0179$ \\
Highest-insulin third & $-0.0461 \pm 0.0010$ & $-0.0413$ & $-0.0466 \pm 0.0018$ & $-0.0435 \pm 0.0019$ & $-0.0540$ & $-0.0471 \pm 0.0036$ \\
\bottomrule
\end{tabular}

%% file: superdose.bbl
\begin{thebibliography}{24}
\providecommand{\natexlab}[1]{#1}
\providecommand{\url}[1]{\texttt{#1}}
\expandafter\ifx\csname urlstyle\endcsname\relax
  \providecommand{\doi}[1]{doi: #1}\else
  \providecommand{\doi}{doi: \begingroup \urlstyle{rm}\Url}\fi

\bibitem[Battelino et~al.(2019)Battelino, Danne, Bergenstal, Amiel, Beck,
  Biester, et~al.]{Battelino_2019}
Tadej Battelino, Thomas Danne, Richard~M. Bergenstal, Stephanie~A. Amiel, Roy
  Beck, Torben Biester, et~al.
\newblock Clinical targets for continuous glucose monitoring data
  interpretation: Recommendations from the international consensus on time in
  range.
\newblock \emph{Diabetes Care}, 42\penalty0 (8):\penalty0 1593--1603, 2019.
\newblock ISSN 1935-5548.
\newblock \doi{10.2337/dci19-0028}.

\bibitem[Bengio et~al.(2013)Bengio, L{\'e}onard, and
  Courville]{bengio2013straightthrough}
Yoshua Bengio, Nicholas L{\'e}onard, and Aaron Courville.
\newblock Estimating or propagating gradients through stochastic neurons for
  conditional computation.
\newblock arXiv:1308.3432, 2013.

\bibitem[Bradbury et~al.(2018)Bradbury, Frostig, Hawkins, Johnson, Leary,
  Maclaurin, Necula, Paszke, VanderPlas, Wanderman-Milne, and
  Zhang]{bradbury2018jax}
James Bradbury, Roy Frostig, Peter Hawkins, Matthew~James Johnson, Chris Leary,
  Dougal Maclaurin, George Necula, Adam Paszke, Jake VanderPlas, Skye
  Wanderman-Milne, and Qiao Zhang.
\newblock {JAX}: composable transformations of {Python+NumPy} programs.
\newblock \url{http://github.com/jax-ml/jax}, 2018.

\bibitem[Chen et~al.(2018)Chen, Rubanova, Bettencourt, and
  Duvenaud]{chen2018neuralode}
Ricky T.~Q. Chen, Yulia Rubanova, Jesse Bettencourt, and David Duvenaud.
\newblock Neural ordinary differential equations.
\newblock \emph{arXiv preprint arXiv:1806.07366}, 2018.

\bibitem[Conley et~al.(2021)Conley, Rich, and Montero]{Conley_2021}
Rebecca Conley, Rebecca~L. Rich, and Jennifer Montero.
\newblock Safety of a nurse-driven standardized potassium replacement protocol
  in critically ill patients with renal insufficiency.
\newblock \emph{Critical Care Nurse}, 41\penalty0 (2):\penalty0 e10--e16, 2021.
\newblock \doi{10.4037/ccn2021549}.

\bibitem[Dalla~Man et~al.(2007)Dalla~Man, Rizza, and Cobelli]{Dalla_Man_2007}
Chiara Dalla~Man, Robert~A. Rizza, and Claudio Cobelli.
\newblock Meal simulation model of the glucose-insulin system.
\newblock \emph{IEEE Transactions on Biomedical Engineering}, 54\penalty0
  (10):\penalty0 1740--1749, October 2007.
\newblock ISSN 0018-9294.
\newblock \doi{10.1109/tbme.2007.893506}.

\bibitem[Ha and Schmidhuber(2018)]{ha2018worldmodels}
David Ha and J{\"u}rgen Schmidhuber.
\newblock World models.
\newblock \emph{arXiv preprint arXiv:1803.10122}, 2018.

\bibitem[Haarnoja et~al.(2018)Haarnoja, Zhou, Abbeel, and
  Levine]{haarnoja2018sac}
Tuomas Haarnoja, Aurick Zhou, Pieter Abbeel, and Sergey Levine.
\newblock Soft actor-critic: Off-policy maximum entropy deep reinforcement
  learning with a stochastic actor.
\newblock In \emph{Proceedings of the 35th International Conference on Machine
  Learning}, volume~80 of \emph{Proceedings of Machine Learning Research},
  pages 1861--1870, 2018.

\bibitem[Hafner et~al.(2020)Hafner, Lillicrap, Ba, and
  Norouzi]{hafner2020dreamer}
Danijar Hafner, Timothy Lillicrap, Jimmy Ba, and Mohammad Norouzi.
\newblock Dream to control: Learning behaviors by latent imagination.
\newblock In \emph{International Conference on Learning Representations}, 2020.

\bibitem[Hallow et~al.(2014)Hallow, Lo, Beh, Rodrigo, Ermakov, Friedman,
  de~Leon, Sarkar, Xiong, Sarangapani, Schmidt, Webb, and Kondic]{Hallow_2014}
K.~Melissa Hallow, Arthur Lo, Jeni Beh, Manoj Rodrigo, Sergey Ermakov, Stuart
  Friedman, Hector de~Leon, Anamika Sarkar, Yuan Xiong, Ramesh Sarangapani,
  Henning Schmidt, Randy Webb, and Anna~Georgieva Kondic.
\newblock A model-based approach to investigating the pathophysiological
  mechanisms of hypertension and response to antihypertensive therapies:
  extending the guyton model.
\newblock \emph{American Journal of Physiology-Regulatory, Integrative and
  Comparative Physiology}, 306\penalty0 (9):\penalty0 R647--R662, May 2014.
\newblock ISSN 1522-1490.
\newblock \doi{10.1152/ajpregu.00039.2013}.

\bibitem[Hoekstra et~al.(2010)Hoekstra, Vogelzang, Drost, Janse, Loef, van~der
  Horst, Zijlstra, and Nijsten]{Hoekstra_2010}
Miriam Hoekstra, Mathijs Vogelzang, Jos{\'e}~T. Drost, Marcel Janse, Bert~G.
  Loef, Iwan C.~C. van~der Horst, Felix Zijlstra, and Maarten W.~N. Nijsten.
\newblock Implementation and evaluation of a nurse-centered computerized
  potassium regulation protocol in the intensive care unit -- a before and
  after analysis.
\newblock \emph{BMC Medical Informatics and Decision Making}, 10\penalty0
  (1):\penalty0 5, 2010.
\newblock \doi{10.1186/1472-6947-10-5}.

\bibitem[Janner et~al.(2019)Janner, Fu, Zhang, and Levine]{janner2019mbpo}
Michael Janner, Justin Fu, Marvin Zhang, and Sergey Levine.
\newblock When to trust your model: Model-based policy optimization.
\newblock \emph{arXiv preprint arXiv:1906.08253}, 2019.

\bibitem[Kovatchev et~al.(2009)Kovatchev, Breton, Dalla~Man, and
  Cobelli]{Kovatchev_2009}
Boris~P. Kovatchev, Marc Breton, Chiara Dalla~Man, and Claudio Cobelli.
\newblock In silico preclinical trials: A proof of concept in closed-loop
  control of type 1 diabetes.
\newblock \emph{Journal of Diabetes Science and Technology}, 3\penalty0
  (1):\penalty0 44--55, January 2009.
\newblock ISSN 1932-2968.
\newblock \doi{10.1177/193229680900300106}.

\bibitem[Layton(2026)]{layton2026surrogate}
Anita~T. Layton.
\newblock Neural network surrogates enable robust and accessible modeling of
  renal epithelial transport.
\newblock \emph{Physiological Reports}, 14\penalty0 (10):\penalty0 e70921,
  2026.
\newblock \doi{10.14814/phy2.70921}.

\bibitem[Liao et~al.(2026)Liao, Shao, Long, Zakka, Horowitz, Abbeel, and
  Sreenath]{liao2026supermimic}
Qiayuan Liao, Yiyang Shao, Junfeng Long, Kevin Zakka, Roberto Horowitz, Pieter
  Abbeel, and Koushil Sreenath.
\newblock {SuperMimic}: Scaling humanoid whole-body control with one
  differentiable world model.
\newblock \emph{arXiv preprint arXiv:2610.28480}, 2026.

\bibitem[Magni et~al.(2007)Magni, Raimondo, Bossi, Dalla~Man, De~Nicolao,
  Kovatchev, and Cobelli]{Magni_2007}
Lalo Magni, Davide~M. Raimondo, Luca Bossi, Chiara Dalla~Man, Giuseppe
  De~Nicolao, Boris Kovatchev, and Claudio Cobelli.
\newblock Model predictive control of type 1 diabetes: An in silico trial.
\newblock \emph{Journal of Diabetes Science and Technology}, 1\penalty0
  (6):\penalty0 804--812, November 2007.
\newblock ISSN 1932-2968.
\newblock \doi{10.1177/193229680700100603}.

\bibitem[Preston et~al.(2015)Preston, Afshartous, Rodco, Alonso, and
  Garg]{preston2015kaliuretic}
Richard~A. Preston, David Afshartous, Rolando Rodco, Alberto~B. Alonso, and
  Dyal~C. Garg.
\newblock Evidence for a gastrointestinal-renal kaliuretic signaling axis in
  humans.
\newblock \emph{Kidney International}, 88\penalty0 (6):\penalty0 1383--1391,
  2015.
\newblock \doi{10.1038/ki.2015.243}.

\bibitem[Raissi et~al.(2019)Raissi, Perdikaris, and Karniadakis]{Raissi_2019}
M.~Raissi, P.~Perdikaris, and G.E. Karniadakis.
\newblock Physics-informed neural networks: A deep learning framework for
  solving forward and inverse problems involving nonlinear partial differential
  equations.
\newblock \emph{Journal of Computational Physics}, 378:\penalty0 686--707,
  February 2019.
\newblock ISSN 0021-9991.
\newblock \doi{10.1016/j.jcp.2018.10.045}.

\bibitem[Schulman et~al.(2017)Schulman, Wolski, Dhariwal, Radford, and
  Klimov]{schulman2017ppo}
John Schulman, Filip Wolski, Prafulla Dhariwal, Alec Radford, and Oleg Klimov.
\newblock Proximal policy optimization algorithms.
\newblock \emph{arXiv preprint arXiv:1707.06347}, 2017.

\bibitem[Stadt et~al.(2022)Stadt, Leete, Devinyak, and
  Layton]{stadt2022potassium}
Melissa~M. Stadt, Jessica Leete, Sophia Devinyak, and Anita~T. Layton.
\newblock A mathematical model of potassium homeostasis: Effect of feedforward
  and feedback controls.
\newblock \emph{PLOS Computational Biology}, 18\penalty0 (12):\penalty0
  e1010607, 2022.
\newblock \doi{10.1371/journal.pcbi.1010607}.

\bibitem[Steil(2013)]{Steil_2013}
Garry~M. Steil.
\newblock Algorithms for a closed-loop artificial pancreas: The case for
  proportional-integral-derivative control.
\newblock \emph{Journal of Diabetes Science and Technology}, 7\penalty0
  (6):\penalty0 1621--1631, 2013.
\newblock \doi{10.1177/193229681300700623}.

\bibitem[Sutton(1991)]{Sutton_1991}
Richard~S. Sutton.
\newblock Dyna, an integrated architecture for learning, planning, and
  reacting.
\newblock \emph{ACM SIGART Bulletin}, 2\penalty0 (4):\penalty0 160--163, 1991.
\newblock ISSN 0163-5719.
\newblock \doi{10.1145/122344.122377}.

\bibitem[Xie(2024)]{xie2018simglucose}
Jinyu Xie.
\newblock Simglucose v0.2.11: A {UVA/Padova} 2008 type 1 diabetes simulator in
  {Python}.
\newblock \url{https://github.com/jxx123/simglucose}, 2024.
\newblock Accessed 2026-11-23.

\bibitem[Xu et~al.(2022)Xu, Makoviychuk, Narang, Ramos, Matusik, Garg, and
  Macklin]{xu2022shac}
Jie Xu, Viktor Makoviychuk, Yashraj Narang, Fabio Ramos, Wojciech Matusik,
  Animesh Garg, and Miles Macklin.
\newblock Accelerated policy learning with parallel differentiable simulation.
\newblock In \emph{International Conference on Learning Representations}, 2022.

\end{thebibliography}
